\documentclass{article} 
\usepackage{iclr2027_conference,times}
\iclrfinalcopy
\usepackage{amsmath,amsfonts,bm}

\def\eqref#1{equation~\ref{#1}}

\def\1{\bm{1}}

\DeclareMathAlphabet{\mathsfit}{\encodingdefault}{\sfdefault}{m}{sl}
\SetMathAlphabet{\mathsfit}{bold}{\encodingdefault}{\sfdefault}{bx}{n}

\usepackage{graphicx}
\usepackage{hyperref}
\usepackage{url}
\usepackage{graphicx}
\usepackage{booktabs}
\usepackage[table]{xcolor}
\usepackage{array}
\usepackage{amssymb}
\usepackage{booktabs}
\usepackage{multirow}
\usepackage{colortbl}
\usepackage{algorithm}
\usepackage{algpseudocode}
\usepackage{tcolorbox}
\usepackage{xcolor}

\title{Accept, Repair, or Restart: Step-Level Risk-Aware SLM–LLM Collaboration}

\author{
Hongyi Yang$^{1}$,
Ke Ma$^{1}$,
Yanshan Li$^{1}$,
Linhui Dai$^{1}$,
Yangxue Li$^{1}$,
Lizheng Zu$^{1,*}$,
Pan Zhou$^{2}$
\\[0.5em]
$^{1}$College of Electronic and Information Engineering,
Shenzhen University, Shenzhen, China
\\
$^{2}$Singapore Management University, Singapore
\\[0.3em]
$^{*}$Corresponding author
}

\begin{document}

\maketitle
\thispagestyle{plain}

\begin{abstract}
Large language model (LLM)–small language model (SLM) collaboration offers an effective way to balance reasoning quality and computational efficiency by selectively invoking stronger models. However, existing methods typically determine collaboration through response-level confidence or fixed escalation rules, overlooking step-level failures in reasoning trajectories and the need for adaptive interventions tailored to different failure patterns. To address these problems, we propose step-level Risk-Aware Dynamic Action Allocation (RADA), a framework that formulates SLM–LLM collaboration as a risk-aware multi-action decision problem. RADA jointly models global response reliability and step-level reasoning risk to determine when LLM intervention is needed, adapts the intervention criterion using calibrated quality estimates of previously selected actions, and selects the intervention scope between local revision and full regeneration based on the identified failure pattern. Across mathematical and general reasoning benchmarks and multiple SLM--LLM pairs, RADA achieves the highest average accuracy among the evaluated collaboration methods. It improves average mathematical reasoning accuracy by up to 4.33 percentage points over the best-performing baseline while maintaining a favorable accuracy--computation trade-off.
\end{abstract}

\section{Introduction}

Large language models (LLMs) achieve strong performance on complex reasoning tasks, particularly when combined with chain-of-thought prompting and increased test-time computation~\citep{wei2022chain,snell2025scaling}. However, longer reasoning trajectories also increase token consumption, latency, and inference cost. Small language models (SLMs) offer a cheaper alternative, and recent work~\citep{zhu2024distilling,xu2025phi4mini} has improved their reasoning ability through distillation and specialized training, yet a clear performance gap remains on difficult problems~\citep{li2025small}. The key challenge is therefore not simply to minimize inference cost, but to determine when additional LLM computation is worthwhile and how it should be allocated to improve reasoning accuracy without excessive overhead.

Recent studies on LLM--SLM collaboration~\citep{chen2023frugalgpt,ding2024hybrid,ong2025routellm,ding2025bestroute,barrak2025cargo,zhang2026corea} allocate computation by routing queries between models with different capabilities. However, their decisions are largely based on query-level or response-level signals, such as difficulty, confidence, or estimated quality. Such coarse-grained assessment is insufficient for multi-step reasoning, where errors may occur in only a few intermediate steps while the rest of the reasoning remains reliable. Process-level supervision~\citep{lightman2024let} has demonstrated the value of evaluating intermediate reasoning steps, while recent fine-grained collaboration methods further use local difficulty or confidence to offload selected reasoning segments or steps to stronger models~\citep{akhauri2025splitreason,lee2026confidence}. Nevertheless, these methods primarily use step-level signals as local routing criteria, without jointly assessing overall response reliability and identifying where reasoning failures occur within the trajectory.

Beyond locating unreliable reasoning, an effective collaboration framework must also determine whether additional LLM computation is necessary and how such computation should be allocated. Some SLM--LLM collaboration methods formulate escalation as a binary decision: whether to invoke a stronger model or retain the SLM output. However, different queries may exhibit diverse levels of uncertainty and require different amounts of reasoning resources, making fixed escalation strategies insufficient for adaptive computation allocation. Some confidence-based routing and cascade methods~\citep{ding2025bestroute, chuang2024learning, shah2025select} rely on predefined confidence or quality thresholds, treating the escalation criterion as fixed across different queries and model states. However, the reliability of SLM outputs can vary substantially, and confidence itself may not always correlate with correctness~\citep{kapoor2024large}. Recent work such as MESS+~\citep{woisetschlager2026mess+} introduces history-aware adaptation based on quality feedback, but operates primarily at the request-level model-selection stage without incorporating the risk profile of the current reasoning trajectory. 

A further challenge lies in determining the appropriate scope of LLM intervention. Recent collaboration methods assign selected reasoning steps or segments to stronger models~\citep{akhauri2025splitreason,lee2026confidence}, enabling targeted assistance without regenerating the entire solution. However, a fixed form of local intervention is not always sufficient: localized errors may require only partial revision, whereas dispersed or early structural errors may call for full regeneration. Existing methods cannot tailor the intervention scope to different failure patterns. Together, these limitations leave three key decisions unresolved in SLM--LLM collaboration: where the reasoning is unreliable, when stronger-model computation is necessary, and how broadly the LLM should intervene.

\begin{figure}[t]
    \centering
    \includegraphics[width=0.75\linewidth]{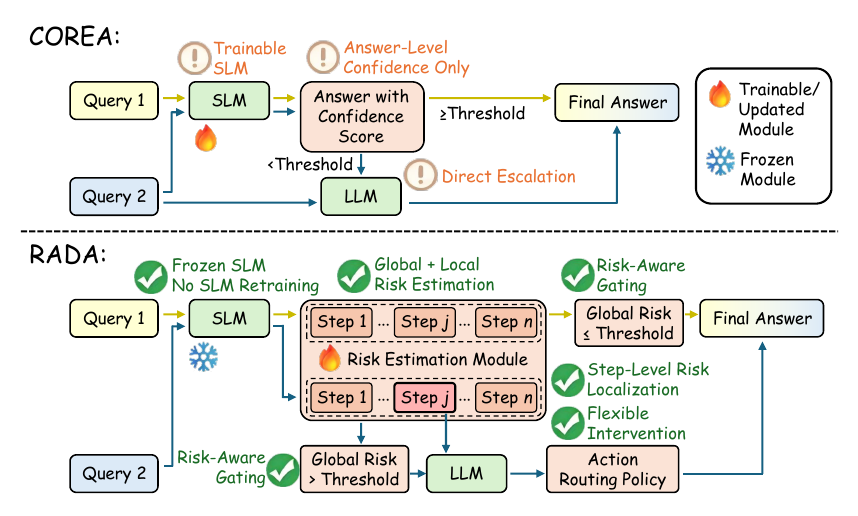}
    \caption{Comparison between COREA~\citep{zhang2026corea} and our RADA. (a) COREA uses a static threshold over response-level confidence from a fine-tuned SLM to decide whether to retain the SLM output or escalate to the LLM. (b) RADA jointly models global and step-level reasoning risks to localize unreliable reasoning steps, adaptively determine whether LLM intervention is needed, and select the appropriate intervention scope.}
    \label{fig:introduction}
\end{figure}

\textbf{Contributions.} To address these problems, as shown in Fig.~\ref{fig:introduction}, we propose step-level Risk-Aware Dynamic Action Allocation (RADA), which formulates SLM--LLM collaboration as a decision among three actions: retaining the SLM response, local revision, and full LLM regeneration. Given an SLM reasoning trajectory, RADA estimates global response-level and local step-level risks. It uses the global risk estimate to determine whether LLM intervention is needed, with the escalation threshold adapted using calibrated quality estimates of previously selected actions. For queries requiring intervention, it selects local revision or full regeneration based on the distribution of local risks and the role of the highest-risk step, before executing the selected intervention. Experiments across mathematical and general reasoning benchmarks and multiple SLM--LLM pairs show that RADA consistently outperforms existing collaboration methods, improving mathematical reasoning accuracy by up to 4.33 percentage points while maintaining a favorable accuracy--computation trade-off.

\section{Related Work}

\paragraph{LLM Routing.}
LLM routing aims to balance model capability and inference cost by allocating queries across models with different computational budgets. FrugalGPT~\citep{chen2023frugalgpt} constructs model cascades to balance quality and cost, while Hybrid LLM~\citep{ding2024hybrid} routes queries according to predicted difficulty and desired quality. More recent methods improve query-level routing by learning model preferences or explicitly modeling query--model relations~\citep{ong2025routellm,song2025irt,shao2025radialrouter}. Beyond model selection, BEST-Route~\citep{ding2025bestroute} jointly determines the model and test-time sampling budget, while RADAR~\citep{fernandez2026radar} extends routing to model--budget configurations based on query difficulty and model capability. MixLLM~\citep{wang2025mixllm} further considers quality--cost--latency trade-offs, and MESS+~\citep{woisetschlager2026mess+} adapts request-level model selection using satisfaction feedback under service-quality constraints.

\begin{figure}[t]
    \centering
    \includegraphics[width=1\linewidth]{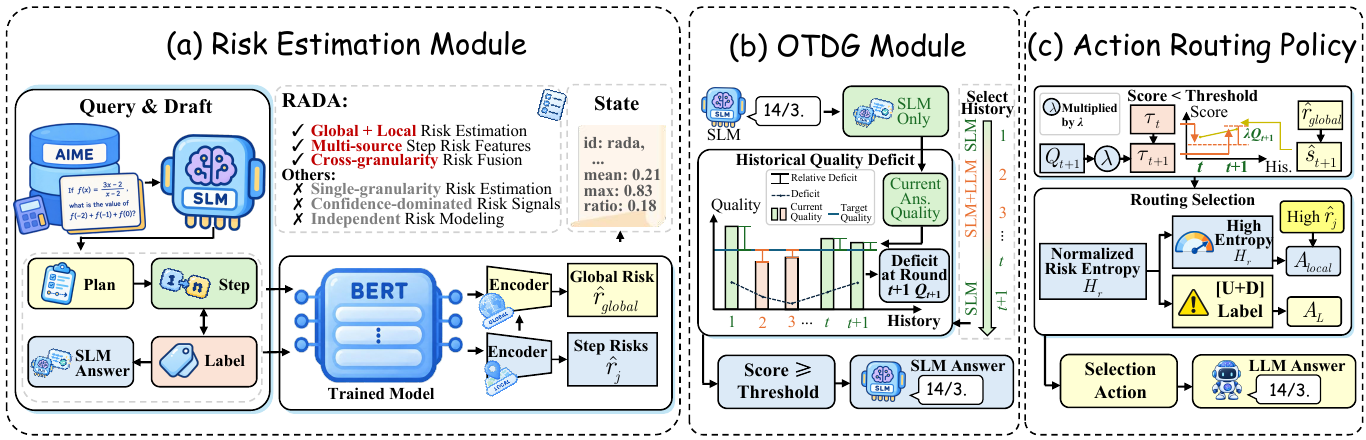}
    \caption{Overview of RADA. (a) Risk Estimation Module, which estimates global response-level and local step-level risks; (b) Dynamic Threshold Gating (DTG) Module, which dynamically adjusts the allocation criterion based on historical quality feedback; and (c) Action Routing Policy, which determines the intervention scope according to the distribution and structural roles of local risks.}
    \label{fig:framework}
\end{figure}

\paragraph{Reasoning Reliability.}
Reliable computation allocation requires estimating whether model outputs can be trusted. Existing methods have explored response-level reliability through meaning-aware uncertainty estimation~\citep{lin2023generating,bakman2024mars}, verbalized uncertainty and confidence~\citep{yona2024uncertainty,xu2024sayself}, and internal representations for truthfulness prediction~\citep{azaria2023internal}. Training-based methods further improve uncertainty expression and confidence calibration~\citep{liu2024can,leng2025taming}, while process supervision evaluates the correctness of intermediate reasoning steps~\citep{lightman2024let}. Reliability signals have also been incorporated into routing and escalation~\citep{gupta2024language}: CARGO~\citep{barrak2025cargo} performs confidence-aware routing, COREA~\citep{zhang2026corea} uses calibrated SLM confidence for LLM deferral, and CP-Router~\citep{su2026cp} uses conformal uncertainty for model selection.

\paragraph{Fine-Grained LLM Intervention.}
Recent methods perform fine-grained LLM--SLM collaboration within the reasoning process. Token-level methods selectively invoke stronger models for critical tokens~\citep{zheng2025citer,fu2026r2r,she2025token}, while step and segment-level methods allocate stronger-model computation according to confidence, learned difficulty, or process-level feedback~\citep{lee2026confidence,akhauri2025splitreason,kapoor2026trim,liao2025reward}. SpecReason~\citep{pan2026specreason} uses a lightweight model to generate speculative reasoning steps for stronger-model correction. Related methods further organize collaboration through plans or subtasks~\citep{lee2025collaborative,shao2025route}. Related work on post-generation refinement includes GLoRe~\citep{havrilla2024glore}, which generates global and local revisions of an existing answer and uses an outcome reward model to select among the original and revised candidates.

\section{Method}

We first introduce the overall framework of Risk-Aware Dynamic Action Allocation (RADA) for SLM--LLM collaboration in Sec.~\ref{sec:framework}. We then elaborate on its three key stages: Risk Estimation Module (Sec.~\ref{sec:risk_modeling}), Dynamic Threshold Gating Module (Sec.~\ref{sec:quality_calibration}), and Action Routing Policy (Sec.~\ref{sec:intervention_selection}).

\subsection{Risk-aware Multi-Action Collaboration Framework}
\label{sec:framework}

As illustrated in Fig.~\ref{fig:framework}, RADA formulates SLM--LLM collaboration as a risk-aware multi-action allocation problem. Given an SLM-generated reasoning trajectory, RADA estimates global response-level and local step-level risks and selects an action from $\mathcal{A}=\{A_S,A_{\mathrm{local}},A_L\}$, where $A_S$, $A_{\mathrm{local}}$, and $A_L$ denote direct SLM response, local revision, and full LLM regeneration, respectively. Global and local risks determine escalation and intervention scope, and the estimated risks are subsequently used for adaptive gating and intervention selection.

\subsection{Risk Estimation Module}
\label{sec:risk_modeling}

\begin{figure}[t]
    \centering
    \includegraphics[width=0.7\linewidth]{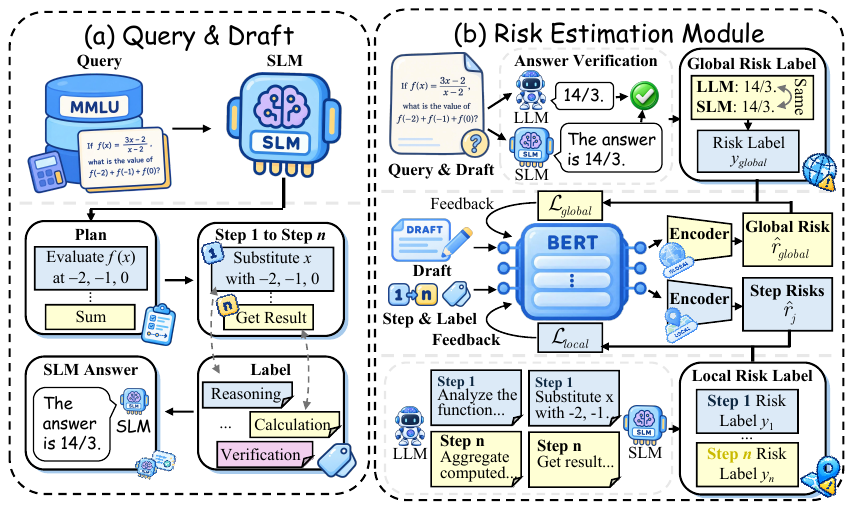}
    \caption{Training process of the Risk Estimation Module. Given a query and an SLM-generated reasoning trajectory, the module learns global response-level and local step-level risks from LLM-generated weak supervision. (1) The LLM judge evaluates individual reasoning steps to generate local risk labels; (2) the complete response is evaluated to provide global risk supervision; and (3) the shared encoder and two prediction heads are jointly optimized to estimate risks at both granularities.}
    \label{fig:risk_training}
\end{figure}

A single reliability signal cannot distinguish different failure patterns. Some responses require full regeneration, while others only contain localized errors that can be corrected by targeted revision. Therefore, we introduce a dual-granularity Risk Estimation Module consisting of a shared BERT encoder with local and global risk heads. The overall training procedure is illustrated in Fig.~\ref{fig:risk_training}.

\textbf{Local Risk Head.}
Given a query $x_q$, let $(s_1,\ldots,s_m)$ denote the SLM-generated reasoning trajectory, where $s_j$ is the textual content of the $j$th step and $m$ is the number of steps. After generating the trajectory, the SLM assigns each step a role label $c_j$ from seven predefined reasoning roles, $\mathcal{C}=\{\text{Understanding}, \text{Decomposition}, \text{Equation Setup}, \text{Reasoning}, \text{Calculation}, \text{Verification}, \text{Final Answer}\}$. We encode each step together with its role label using the shared BERT encoder and concatenate the resulting representation with its average token entropy to predict local risk:
\begin{equation}
\hat{r}_j=\sigma\left(
W_l\left[
\mathrm{BERT}([s_j,c_j]);
-\frac{1}{|\mathcal{T}_j|}
\sum_{n\in\mathcal{T}_j}\sum_{v=1}^{V}
p_n(v\mid x_q,o_{<n})
\log p_n(v\mid x_q,o_{<n})
\right]+b_l
\right),
\end{equation}
where $\mathcal{T}_j$ contains the token positions belonging to step $s_j$ in the SLM output, and $V$ is the SLM vocabulary size. Here, $o_{<n}$ denotes the previously generated tokens, and $p_n(v\mid x_q,o_{<n})$ is the SLM probability assigned to vocabulary token $v$ at position $n$. The encoder produces a fixed-dimensional representation, $\sigma$ is the sigmoid function, and $W_l$ and $b_l$ are learnable parameters. Higher values of $\hat{r}_j$ indicate greater predicted risk.

For training, we use the corresponding LLM in each SLM--LLM pair as an offline judge to evaluate each reasoning step and assign a risk label $\ell_j\in[0,1]$, with higher values indicating greater risk. The local risk head is trained using the focal binary cross-entropy loss:
\begin{equation}
L_{\mathrm{local}}
=
\frac{1}{m}\sum_{j=1}^{m}
\mathrm{FocalBCE}(\hat{r}_j,\ell_j).
\end{equation}
The LLM judge is used only for offline supervision.

\textbf{Global Risk Head.}
To estimate response-level risk, we encode the query $x_q$, intermediate states $d$, and the complete SLM-generated reasoning trajectory $r=(s_1,\ldots,s_m)$ using the shared BERT encoder, obtaining the global representation $z=\mathrm{BERT}([x_q,d,r])$. This representation captures query-level and trajectory-level context that complements the step-level features used by the local head.

We further concatenate the global representation with the maximum and mean local risk scores across the $m$ reasoning steps, yielding $\hat{z}=[z;\max_j\hat{r}_j;\operatorname{mean}_j\hat{r}_j]$. The global risk head then predicts the response-level risk as $\hat{r}_{\mathrm{global}}=\sigma(W_g\hat{z}+b_g)$, where $W_g$ and $b_g$ are learnable parameters.

The global risk head is trained with $L_{\mathrm{global}}=\mathrm{BCE}(\hat{r}_{\mathrm{global}},y_{\mathrm{global}})$, where $y_{\mathrm{global}}\in[0,1]$ is the response-level risk label provided by the offline LLM judge, with higher values indicating greater risk. The two heads and their shared encoder are jointly optimized through $L_{\mathrm{risk}}=w_gL_{\mathrm{global}}+w_lL_{\mathrm{local}}$, where $w_g$ and $w_l$ weight the global and local objectives, respectively. The loss-weight settings are provided in EXPERIMENTS~\ref{app:loss_weight}.

During inference, $\hat{r}_{\mathrm{global}}$ is used by the Dynamic Threshold Gating Module to determine whether LLM intervention is needed. The local risk scores $\{\hat{r}_j\}_{j=1}^{m}$, together with the step roles, guide the Action Routing Policy in selecting the intervention scope.

\subsection{Dynamic Threshold Gating Module}
\label{sec:quality_calibration}

We introduce a lightweight gating mechanism that adapts the confidence threshold using the cumulative quality deficit estimated from previously selected actions. This mechanism dynamically balances direct SLM responses and additional LLM intervention.

During offline calibration, we evaluate the three candidate actions on an independent calibration set and obtain calibrated expected quality scores $\hat{g}_{S}$, $\hat{g}_{\mathrm{local}}$, and $\hat{g}_{L}$ for direct SLM response, local revision, and full LLM regeneration, respectively. These action-specific quality estimates remain fixed during inference. Details of the calibration process are provided in Appendix~\ref{app:calibration}.

During inference, we maintain a quality deficit $Q_t$ and a confidence threshold $\tau_t$, initialized with $Q_0=0$ and an initial threshold $\tau_0\in[0,1]$. At round $t$, the global risk estimate for the current query is converted into a confidence score $\mathrm{conf}_t=1-\hat{r}_{\mathrm{global}}$. If $\mathrm{conf}_t>\tau_t$, the SLM response is returned directly; otherwise, the query is passed to the Action Routing Policy for intervention selection.

After executing the selected action, we use its corresponding calibrated expected quality as $g_t$ and update the quality deficit as $Q_{t+1}=Q_t+\gamma-g_t$, where $\gamma\in[0,1]$ denotes the target response quality. The confidence threshold for the next query is then updated as $\tau_{t+1}=\operatorname{clip}(\tau_t+\lambda Q_{t+1},0,1)$, where $\lambda>0$ controls the update rate and $\operatorname{clip}(\cdot,0,1)$ constrains the threshold to $[0,1]$. A positive $Q_{t+1}$ increases the threshold and makes SLM acceptance more conservative, whereas a negative $Q_{t+1}$ decreases it, subject to clipping.

\subsection{Action Routing Policy}
\label{sec:intervention_selection}

The Action Routing Policy requires no additional training and selects between local revision and full regeneration for queries escalated by the Dynamic Threshold Gating Module. The selection depends on the distribution of local risks and the structural roles of reasoning steps.

The escalation action set is $\{A_{\mathrm{local}},A_L\}$. For local revision $A_{\mathrm{local}}$, let $j_h=\min\{j:\hat{r}_j>\eta\}$ denote the first high-risk step, where $\eta$ is the local risk threshold. The LLM preserves the preceding prefix $s_{<j_h}=[s_1,\ldots,s_{j_h-1}]$ and regenerates the remaining trajectory, yielding $O_{\mathrm{local}}=s_{<j_h}\oplus\mathrm{LLM}(x_q,s_{<j_h})$, where $\oplus$ denotes text concatenation and the LLM returns only the continuation. For full regeneration $A_L$, the LLM solves the original query independently, yielding $O_L=\mathrm{LLM}(x_q)$.

Given the local risk scores $\{\hat{r}_j\}_{j=1}^{m}$, we compute risk weights as $\pi_j=\hat{r}_j/(\sum_{k=1}^{m}\hat{r}_k+\epsilon)$, where $\epsilon>0$ is a small constant for numerical stability. For $m>1$, we characterize risk dispersion using the entropy-based score $H_r=-\frac{1}{\log m}\sum_{j=1}^{m}\pi_j\log\pi_j$.

To further characterize risk concentration in adjacent steps, we compute the maximum contiguous risk mass over a window of at most $w$ steps:
\begin{equation}
C_w=
\max_{\substack{1\leq a\leq b\leq m\\b-a+1\leq w}}
\sum_{j=a}^{b}\pi_j,
\end{equation}
where $w$ is the maximum window length measured in reasoning steps. Thus, $C_w$ captures the largest risk mass contained in a contiguous span of at most $w$ steps.

Errors in understanding or decomposition may propagate through subsequent reasoning. We therefore define the structural role set $\mathcal{C}_{\mathrm{struct}}=\{\text{Understanding},\text{Decomposition}\}$. Let $j^*=\arg\max_j\hat{r}_j$ denote the highest-risk step. If $c_{j^*}\in\mathcal{C}_{\mathrm{struct}}$, the policy selects full regeneration. Here, $j^*$ determines the role-based routing condition, while $j_h$ determines the starting point of local revision.

For an escalated query, the intervention action is selected as
\begin{equation}
A(x_q)=
\begin{cases}
A_{\mathrm{local}},
& H_r<0.5 \land C_w>0.6
  \land c_{j^*}\notin\mathcal{C}_{\mathrm{struct}},\\
A_L, & \text{otherwise}.
\end{cases}
\end{equation}

\section{EXPERIMENTS}
\subsection{Experimental Setup}

\textbf{Datasets.}
We evaluate mathematical reasoning on MATH-500~\citep{hendrycks2021math,lightman2024let}, Omni-MATH~\citep{gao2025omnimath}, and AIME problems from 2022--2025. MATH-500 and Omni-MATH additionally include difficulty labels, enabling analysis across different levels of reasoning complexity. For broader reasoning, we use MuSiQue~\citep{trivedi2022musique}, the MCQ split of ACPBench~\citep{kokel2025acpbench}, and the Cipher, Counterfactual, and Logic subsets of KOR-Bench~\citep{ma2025kor}.

\textbf{Models.}
We evaluate RADA with three SLM--LLM pairs spanning general-purpose and math-specialized model families: Gemma 3-Instruct (4B/12B)~\citep{gemma2025technical}, Qwen2.5-Instruct (1.5B/7B)~\citep{qwen2024qwen25}, and Qwen2.5-Math-Instruct (1.5B/7B)~\citep{yang2024qwen25math}, where the smaller and larger checkpoints serve as the SLM and LLM, respectively. Gemma 3-Instruct is evaluated on both benchmark groups. For the Qwen family, we use Qwen2.5-Math-Instruct for mathematical reasoning and Qwen2.5-Instruct for broader reasoning.

\textbf{Metrics.}
We report accuracy (ACC), inference FLOPs, and Accuracy-per-FLOPs (A/F). ACC measures final-answer correctness. FLOPs are estimated using $2N$ operations per generated token for a model with $N$ parameters and averaged over all queries, reported in units of $10^{12}$. A/F is defined as ACC divided by FLOPs and measures accuracy achieved per unit of inference computation. For each benchmark, we report all three metrics together with their averages within each model pair. All methods are evaluated on the same test instances under identical generation settings. Samples that reach the maximum generation or context length are explicitly tracked to ensure consistent treatment across methods.

\textbf{Implementation Details.}
We train the Risk Estimation Module on 90\% of a corpus comprising MMLU, GSM8K, Nectar, and the publicly released DeepMath-16K instruction-tuning subset, reserving the remaining 10\% for calibration.  We set the global and local loss weights to $w_g=0.3$ and $w_l=0.7$, respectively, and the local risk threshold to 0.2. For the Dynamic Threshold Gating Module, we initialize $Q_0=0$ and select the target quality $\gamma$, update coefficient $\lambda$, and base confidence threshold $\tau_0$ exclusively on the calibration split (Appendix A). This split also provides response-quality estimates for each candidate action. The selected hyperparameters remain fixed during evaluation, and all methods process samples sequentially in the original benchmark order. All experiments use two NVIDIA GeForce RTX 4090 GPUs and vLLM~\citep{kwon2023efficient} with a temperature of 0.7. Baseline details are provided in Appendix~\ref{app:baselines}.

\subsection{Main Results}
\textbf{Mathematical Reasoning.}
The results on mathematical reasoning benchmarks are presented in Table~\ref{tab:math_results}. RADA achieves the highest average accuracy among collaborative methods for both model pairs and consistently outperforms the competing collaborative baselines on MATH500, OmniMath, and AIME. For Gemma3-Instruct 4B--12B, RADA improves the average accuracy from 38.37\% with STEER to 42.70\%, corresponding to a gain of 4.33 percentage points, while achieving the highest average A/F among collaborative methods. For Qwen2.5-Math-Instruct 1.5B--7B, RADA improves the strongest baseline in average accuracy, COREA, from 34.83\% to 36.64\%, while reducing the average FLOPs from 11.64 to 10.28. Overall, RADA consistently improves mathematical reasoning accuracy across both model pairs while maintaining competitive inference efficiency.

\begin{table}[t]
\caption{Results on mathematical reasoning datasets. Best measures are in bold, and the second best underlined.}
\label{tab:math_results}

\begin{center}

\scriptsize
\setlength{\tabcolsep}{2.2pt}
\renewcommand{\arraystretch}{1.12}

\begin{tabular}{@{}
l
c
rrr
rrr
rrr
>{\columncolor{gray!15}}r
>{\columncolor{gray!15}}r
>{\columncolor{gray!15}}r
@{}}

\toprule

\multirow{2}{*}{\textbf{Method}}
&
\multirow{2}{*}{\shortstack[c]{\textbf{Allocation}\\\textbf{Granularity}}}
&
\multicolumn{3}{c}{\textbf{MATH500}}
&
\multicolumn{3}{c}{\textbf{OmniMath}}
&
\multicolumn{3}{c}{\textbf{AIME}}
&
\multicolumn{3}{c}{\textbf{Average}}
\\

\cmidrule(lr){3-5}
\cmidrule(lr){6-8}
\cmidrule(lr){9-11}
\cmidrule(lr){12-14}

&
&
Acc$\uparrow$
&
FLOPs$\downarrow$
&
A/F$\uparrow$
&
Acc$\uparrow$
&
FLOPs$\downarrow$
&
A/F$\uparrow$
&
Acc$\uparrow$
&
FLOPs$\downarrow$
&
A/F$\uparrow$
&
\cellcolor{gray!15}Acc$\uparrow$
&
\cellcolor{gray!15}FLOPs$\downarrow$
&
\cellcolor{gray!15}A/F$\uparrow$
\\

\midrule

\multicolumn{14}{l}{\textbf{Gemma3-Instruct}}
\\

\midrule

4B Only
& --
& 71.80 & 7.34 & 9.79
& 21.95 & 10.93 & 2.01
& 10.83 & 13.59 & 0.80
& 34.86 & 10.62 & 3.28
\\

12B Only
& --
& 84.60 & 18.28 & 4.63
& 28.50 & 31.04 & 0.92
& 15.00 & 36.54 & 0.41
& 42.70 & 28.62 & 1.49
\\

\midrule

SpecReason~\citep{pan2026specreason}
& Step
& 75.00 & 11.67 & 6.43
& 22.02 & 27.89 & 0.79
& 12.50 & 31.36 & 0.40
& 36.51 & 23.64 & 1.54
\\

STEER~\citep{lee2026confidence}
& Step
& 76.00 & 13.55 & 5.61
& 24.10 & 26.25 & 0.92
& 15.00 & 28.56 & 0.53
& \underline{38.37} & \textbf{22.79} & \underline{1.68}
\\

COREA~\citep{zhang2026corea}
& Query
& 75.60 & 13.88 & 5.45
& 23.13 & 28.16 & 0.82
& 14.17 & 28.05 & 0.51
& 37.63 & \underline{23.36} & 1.61
\\

\textbf{RADA (Ours)}
& Step
& 81.60 & 14.05 & 5.81
& 28.18 & 29.14 & 0.97
& 18.33 & 31.26 & 0.59
& \textbf{42.70} & 24.82 & \textbf{1.72}
\\

\midrule

\multicolumn{14}{l}{\textbf{Qwen2.5-Math-Instruct}}
\\

\midrule

1.5B Only
& --
& 70.40 & 1.68 & 41.90
& 18.74 & 2.56 & 7.32
& 8.33 & 2.61 & 3.19
& 32.49 & 2.28 & 14.25
\\

7B Only
& --
& 78.60 & 10.64 & 7.39
& 25.45 & 20.66 & 1.23
& 11.67 & 17.64 & 0.66
& 38.57 & 16.31 & 2.36
\\

\midrule

SpecReason~\citep{pan2026specreason}
& Step
& 70.60 & 7.82 & 9.03
& 20.17 & 14.84 & 1.36
& 8.33 & 13.81 & 0.60
& 33.03 & 12.16 & 2.72
\\

STEER~\citep{lee2026confidence}
& Step
& 71.40 & 5.98 & 11.94
& 21.68 & 13.35 & 1.62
& 9.17 & 8.66 & 1.06
& 34.08 & \textbf{9.33} & \textbf{3.65}
\\

COREA~\citep{zhang2026corea}
& Query
& 73.40 & 8.35 & 8.79
& 21.93 & 14.44 & 1.52
& 9.17 & 12.12 & 0.76
& \underline{34.83} & 11.64 & 2.99
\\

\textbf{RADA (Ours)}
& Step
& 75.80 & 7.12 & 10.65
& 24.12 & 13.66 & 1.77
& 10.00 & 10.05 & 1.00
& \textbf{36.64} & \underline{10.28} & \underline{3.56}
\\

\bottomrule

\end{tabular}

\end{center}

\end{table}

\begin{table}[t]
\caption{Results on broader reasoning datasets. Best measures are in bold, and the second best underlined.}
\label{tab:broader_results}

\begin{center}

\scriptsize
\setlength{\tabcolsep}{2.2pt}
\renewcommand{\arraystretch}{1.12}

\begin{tabular}{@{}
l
c
rrr
rrr
rrr
>{\columncolor{gray!15}}r
>{\columncolor{gray!15}}r
>{\columncolor{gray!15}}r
@{}}

\toprule

\multirow{2}{*}{\textbf{Method}}
&
\multirow{2}{*}{\shortstack[c]{\textbf{Allocation}\\\textbf{Granularity}}}
&
\multicolumn{3}{c}{\textbf{ACPBench}}
&
\multicolumn{3}{c}{\textbf{MuSiQue}}
&
\multicolumn{3}{c}{\textbf{KOR-Bench}}
&
\multicolumn{3}{c}{\textbf{Average}}
\\

\cmidrule(lr){3-5}
\cmidrule(lr){6-8}
\cmidrule(lr){9-11}
\cmidrule(lr){12-14}

&
&
Acc$\uparrow$
&
FLOPs$\downarrow$
&
A/F$\uparrow$
&
Acc$\uparrow$
&
FLOPs$\downarrow$
&
A/F$\uparrow$
&
Acc$\uparrow$
&
FLOPs$\downarrow$
&
A/F$\uparrow$
&
\cellcolor{gray!15}Acc$\uparrow$
&
\cellcolor{gray!15}FLOPs$\downarrow$
&
\cellcolor{gray!15}A/F$\uparrow$
\\

\midrule

\multicolumn{14}{@{}l}{\textbf{Gemma-4B-12B}}
\\
\midrule

4B Only
& --
& 52.67 & 5.38 & 9.79
& 24.91 & 1.16 & 21.47
& 38.67 & 2.78 & 13.91
& 38.75 & 3.11 & 12.46
\\

12B Only
& --
& 68.33 & 12.86 & 5.31
& 44.02 & 2.86 & 15.39
& 39.87 & 6.89 & 5.79
& 50.74 & 7.54 & 6.73
\\

\midrule

SpecReason~\citep{pan2026specreason}
& Step
& 56.67 & 12.68 & 4.47
& 27.31 & 2.70 & 10.11
& 37.01 & 6.37 & 5.81
& 40.33 & 7.25 & 5.56
\\

STEER~\citep{lee2026confidence}
& Step
& 60.56 & 10.40 & 5.82
& 27.39 & 2.49 & 11.00
& 38.53 & 4.85 & 7.94
& \underline{42.16} & \underline{5.91} & \underline{7.13}
\\

COREA~\citep{zhang2026corea}
& Query
& 59.22 & 10.23 & 5.79
& 27.35 & 2.23 & 12.26
& 38.67 & 5.17 & 7.48
& 41.75 & \textbf{5.88} & 7.10
\\

\textbf{RADA (Ours)}
& Step
& 60.11 & 10.33 & 5.82
& 30.66 & 2.30 & 13.33
& 39.07 & 5.48 & 7.13
& \textbf{43.28} & 6.04 & \textbf{7.17}
\\

\midrule

\multicolumn{14}{@{}l}{\textbf{Qwen2.5-Instruct-1.5B-7B}}
\\
\midrule

1.5B Only
& --
& 56.33 & 2.69 & 20.94
& 19.45 & 0.81 & 24.01
& 35.73 & 1.63 & 21.92
& 37.17 & 1.71 & 21.74
\\

7B Only
& --
& 65.11 & 5.83 & 11.17
& 39.93 & 3.88 & 10.29
& 39.73 & 3.44 & 11.55
& 48.26 & 4.38 & 11.02
\\

\midrule

SpecReason~\citep{pan2026specreason}
& Step
& 56.98 & 5.63 & 10.12
& 34.02 & 3.38 & 10.07
& 37.00 & 3.19 & 11.60
& 42.67 & 4.07 & 10.48
\\

STEER~\citep{lee2026confidence}
& Step
& 57.44 & 4.81 & 11.94
& 36.70 & 2.71 & 13.54
& 38.67 & 2.37 & 16.32
& 44.27 & \textbf{3.30} & \textbf{13.42}
\\

COREA~\citep{zhang2026corea}
& Query
& 58.56 & 5.44 & 10.75
& 36.78 & 2.90 & 12.68
& 38.40 & 2.95 & 13.02
& \underline{44.58} & 3.76 & 11.86
\\

\textbf{RADA (Ours)}
& Step
& 59.44 & 5.47 & 10.87
& 36.53 & 2.86 & 12.77
& 38.83 & 2.92 & 13.30
& \textbf{44.93} & \underline{3.75} & \underline{11.98}
\\

\bottomrule

\end{tabular}

\end{center}

\end{table}

\textbf{Broader Reasoning.}
Table~\ref{tab:broader_results} presents the results on broader reasoning benchmarks, including ACPBench, MuSiQue, and KOR-Bench. RADA achieves the highest average accuracy among collaborative methods for both model pairs, showing that its improvements extend beyond mathematical reasoning benchmarks. For Gemma3-Instruct 4B--12B, RADA improves the average accuracy from 42.16\% with STEER to 43.28\%, while using comparable average FLOPs (6.04 vs.\ 5.91) and achieving the highest average A/F among collaborative methods. For Qwen2.5-Instruct 1.5B--7B, RADA reaches an average accuracy of 44.93\%, compared with 44.58\% for COREA, while using essentially the same average FLOPs (3.75 vs.\ 3.76). These results suggest that the effectiveness of RADA extends across heterogeneous reasoning benchmarks rather than being limited to mathematical reasoning. On the Qwen model pair, STEER achieves a higher average A/F because of its lower computation budget, whereas RADA obtains higher average accuracy at a moderately higher average FLOPs (44.93\% vs.\ 44.27\% accuracy and 3.75 vs.\ 3.30 FLOPs). 

\subsection{Analysis}

\textbf{Sensitivity Analysis of Global and Local Risk Loss Weights}
\label{app:loss_weight}
We analyze different global/local risk loss weights under a fixed 60\% LLM expected invocation rate, retraining the risk module on 450 randomly sampled training examples to reduce repeated-training overhead, with evaluation unchanged and no test samples involved.
As shown in Table~\ref{tab:loss_weight}, the 0.3/0.7 configuration achieves the highest accuracy of 78.00\%, while 0.7/0.3 yields the lowest FLOPs of 14.65 and the highest A/F of 5.270. Overemphasizing either risk component degrades performance, indicating that global and local risks provide complementary information. We therefore adopt 0.3/0.7 as the default configuration, as it achieves the highest accuracy with comparable computational cost.

\textbf{Effectiveness of Global and Local Risk Signals.} To investigate the contribution of global and local risk signals, we conduct an ablation study on MATH500 using the Gemma3-Instruct 4B--12B model pair. All variants are calibrated using the same expected LLM invocation rate of 60\%. As shown in Table~\ref{tab:global_local_ablation}, accuracy drops from 81.60\% to 76.60\% with local risk alone and 76.20\% with global risk alone. Removing both signals further reduces accuracy to 73.60\%. The joint model also achieves the highest A/F, indicating that its accuracy gain does not result from increased LLM usage alone. The results support the complementary roles of the two signals: global risk summarizes response-level reliability, whereas local risk characterizes the step-level distribution of potential reasoning failures. 

\begin{table}[t]
\centering
\normalsize
\setlength{\belowcaptionskip}{\baselineskip}
\setlength{\tabcolsep}{4pt}
\renewcommand{\arraystretch}{1.15}

\begin{minipage}[t]{0.48\linewidth}
\vspace{0pt}
\centering

\caption{Sensitivity analysis of global and local
risk loss weights on MATH500.}
\label{tab:loss_weight}

\scalebox{0.8}{%
\begin{tabular*}{\linewidth}{@{\extracolsep{\fill}}ccccc@{}}
\toprule
\textbf{Global} &
\textbf{Local} &
\textbf{Acc}$\uparrow$ &
\textbf{FLOPs}$\downarrow$ &
\textbf{A/F}$\uparrow$ \\
\midrule
0.1 & 0.9 &
77.60 & \underline{14.84} & \underline{5.229} \\

0.3 & 0.7 &
\textbf{78.00} & 14.92 & 5.228 \\

0.5 & 0.5 &
76.60 & 15.63 & 4.901 \\

0.7 & 0.3 &
77.20 & \textbf{14.65} & \textbf{5.270} \\

0.9 & 0.1 &
\underline{77.80} & 15.86 & 4.905 \\
\bottomrule
\end{tabular*}%
}

\end{minipage}
\hfill
\begin{minipage}[t]{0.48\linewidth}
\vspace{0pt}
\centering

\caption{Analysis of global and local risk estimation
on MATH500 with Gemma 4B--12B.}
\label{tab:global_local_ablation}

\scalebox{0.8}{%
\begin{tabular*}{\linewidth}{@{\extracolsep{\fill}}ccccc@{}}
\toprule
\textbf{Global} &
\textbf{Local} &
\textbf{Acc}$\uparrow$ &
\textbf{FLOPs}$\downarrow$ &
\textbf{A/F}$\uparrow$ \\
\midrule
$\times$ & $\times$ &
73.60 & 14.91 & 4.94 \\

$\checkmark$ & $\times$ &
76.20 & 14.23 & 5.35 \\

$\times$ & $\checkmark$ &
76.60 & 14.35 & 5.34 \\

$\checkmark$ & $\checkmark$ &
\textbf{81.60} & \textbf{14.05} & \textbf{5.81} \\
\bottomrule
\end{tabular*}%
}

\end{minipage}

\end{table}

\begin{figure}[t]
\centering
\includegraphics[width=0.75\linewidth]{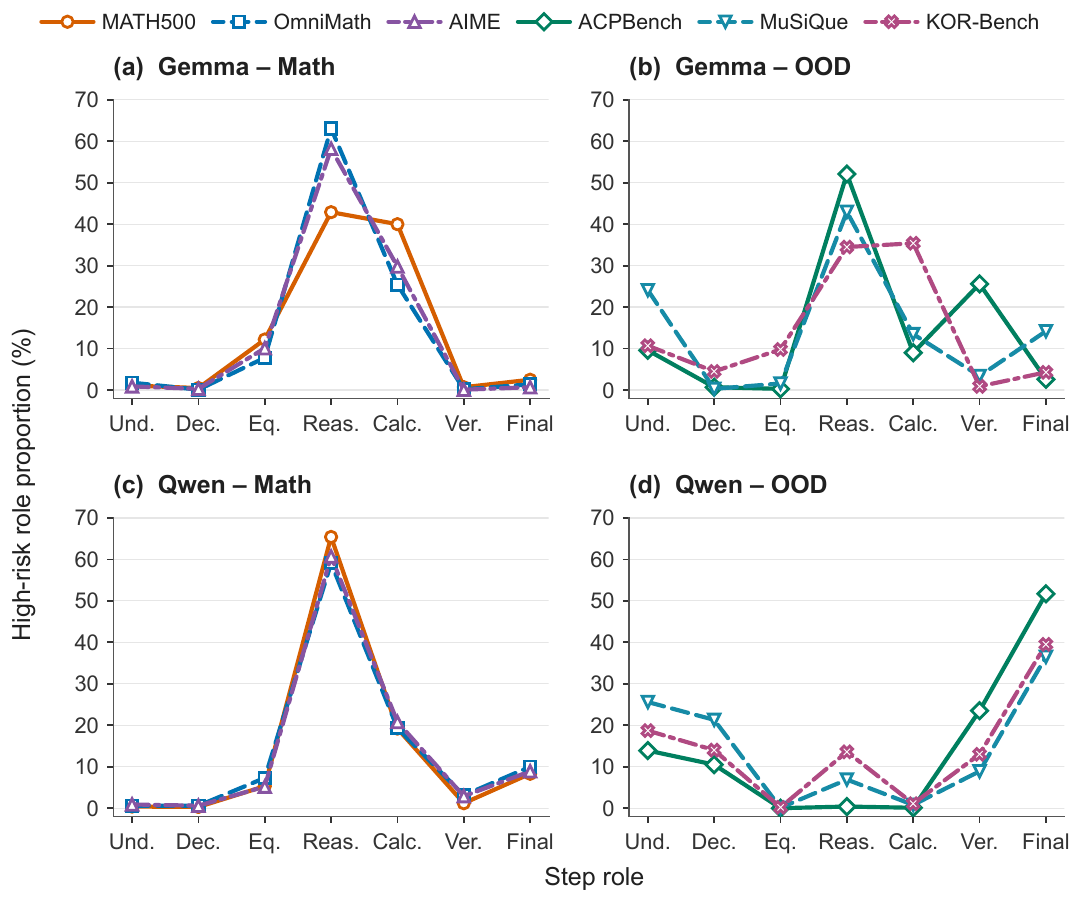}
\caption{Distribution of high-risk reasoning steps across different tasks and model families. Each reasoning step is assigned one of seven predefined roles: Understanding, Decomposition, Equation Setup, Reasoning, Calculation, Verification, and Final Answer.}
\label{fig:risk_distribution}
\end{figure}

\textbf{Step-Level Risk Distribution.} We analyze step-level risk across reasoning roles, benchmarks, and model pairs. Fig.~\ref{fig:risk_distribution} reports the fraction of steps within each role whose predicted local risk exceeds the threshold. For mathematical reasoning benchmarks, high-risk steps are mainly concentrated in reasoning and calculation stages, indicating that errors are more likely to emerge during intermediate derivation rather than at the beginning or final stages. For broader reasoning benchmarks, the patterns are more task-dependent: ACPBench and MuSiQue exhibit higher risk rates in reasoning-related steps, whereas KOR-Bench shows relatively elevated risks in Calculation and Verification. The distributions also differ across model families, indicating that step-level risk patterns are both task- and model-dependent. 

\begin{table}[t]
\caption{Ablation of risk-guided intervention on MATH500 using Gemma3-Instruct 4B--12B. SLM, Full, and Local denote the percentages of samples using the original SLM response, full LLM regeneration, and local LLM revision, respectively.}
\label{tab:intervention_ablation}

\begin{center}

\small
\setlength{\tabcolsep}{7pt}
\renewcommand{\arraystretch}{1.15}

\begin{tabular}{lcccccc}
\toprule
\textbf{Variant} &
\textbf{Acc}$\uparrow$ &
\textbf{FLOPs}$\downarrow$ &
\textbf{A/F}$\uparrow$ &
\textbf{SLM (\%)} &
\textbf{Full (\%)} &
\textbf{Local (\%)} \\
\midrule

w/o Local Revision
& 78.40
& 15.02
& 5.22
& 37.60
& 62.40
& 0.00 \\

w/o Full Regeneration
& 77.80
& 14.60
& 5.33
& 38.80
& 0.00
& 61.20 \\

\midrule

\textbf{RADA}
& \textbf{81.60}
& \textbf{14.05}
& \textbf{5.81}
& 38.40
& 33.40
& 28.20 \\

\bottomrule
\end{tabular}

\end{center}
\end{table}

\textbf{Effectiveness of Risk-Guided Intervention.} We evaluate risk-guided intervention on MATH500 with the Gemma 4B–12B pair, comparing RADA with two variants that apply either full LLM regeneration or local revision to all escalated samples. All variants share the same target LLM invocation budget, although actual invocation rates may differ. As shown in Table~\ref{tab:intervention_ablation}, removing local revision increases computation while reducing accuracy. Compared with full regeneration on all escalated samples, forcing local revision reduces computation but sacrifices accuracy, suggesting that local corrections are insufficient for some samples. RADA achieves the highest accuracy and A/F by adaptively selecting between local revision and full regeneration, demonstrating a better balance between reasoning quality and inference cost.

\section{CONCLUSION}
We introduce Risk-Aware Dynamic Action Allocation (RADA) for efficient SLM--LLM collaborative reasoning. Combining global and local risk estimation with dynamic threshold gating, RADA determines whether and how extensively to intervene, selecting among direct SLM response, local revision, and full LLM regeneration. Experiments across mathematical and broader reasoning benchmarks with multiple model pairs demonstrate that RADA consistently improves reasoning accuracy while maintaining competitive computational efficiency. Further analyses show that global and local risk signals provide complementary guidance for escalation and intervention selection.

\textbf{Limitations.} RADA currently relies on offline LLM-generated supervision for risk estimation and calibrated action-quality estimates for dynamic allocation, which may require recalibration under substantial distribution shifts. In addition, the current framework focuses on two-model collaboration with three predefined actions. Extending RADA to larger model pools and more flexible intervention strategies is an important direction for future work.

\subsection*{AI use statement}

In this work, we used generative AI tools solely for language editing and polishing of the manuscript, including improving grammar, clarity, and academic expression. Generative AI tools were not used to generate research ideas, scientific claims, experimental results, or data analyses. All AI-assisted text was carefully reviewed and revised by the authors to ensure technical correctness, consistency with the original intended meaning, and appropriate scholarly presentation. We take responsibility for the final content of this work, including any text produced with the aid of generative AI.

\bibliography{references}

@inproceedings{barrak2025cargo,
  title={Cargo: A framework for confidence-aware routing of large language models},
  author={Barrak, Amine and Fourati, Yosr and Olchawa, Michael and Ksontini, Emna and Zoghlami, Khalil},
  booktitle={2025 IEEE International Conference on Collaborative Advances in Software and COmputiNg (CASCON)},
  pages={80--89},
  year={2025},
  organization={IEEE}
}

@inproceedings{azaria2023internal,
  title={The internal state of an LLM knows when it’s lying},
  author={Azaria, Amos and Mitchell, Tom},
  booktitle={Findings of the Association for Computational Linguistics: EMNLP 2023},
  pages={967--976},
  year={2023}
}

@article{yang2024qwen25math,
  title={Qwen2.5-math technical report: Toward mathematical expert model via self-improvement},
  author={Yang, An and Zhang, Beichen and Hui, Binyuan and Gao, Bofei and Yu, Bowen and Li, Chengpeng and Liu, Dayiheng and Tu, Jianhong and Zhou, Jingren and Lin, Junyang and others},
  journal={arXiv preprint arXiv:2409.12122},
  year={2024}
}

@inproceedings{gao2025omnimath,
  title={Omni-math: A universal olympiad level mathematic benchmark for large language models},
  author={Gao, Bofei and Song, Feifan and Yang, Zhe and Cai, Zefan and Miao, Yibo and Dong, Qingxiu and Li, Lei and Ma, Chenghao and Chen, Liang and Tang, Zhengyang and others},
  booktitle={International Conference on Learning Representations},
  volume={2025},
  pages={100540--100569},
  year={2025}
}

@article{lee2025collaborative,
  title={Collaborative llm inference via planning for efficient reasoning},
  author={Lee, Byeongchan and Lee, Jonghoon and Kim, Dongyoung and Kim, Jaehyung and Shin, Jinwoo},
  journal={arXiv e-prints},
  pages={arXiv:2506.11578},
  year={2025}
}

@inproceedings{snell2025scaling,
  title={Scaling LLM test-time compute optimally can be more effective than scaling parameters for reasoning},
  author={Snell, Charlie and Lee, Jaehoon and Xu, Kelvin and Kumar, Aviral},
  booktitle={International Conference on Learning Representations},
  volume={2025},
  pages={10131--10165},
  year={2025}
}

@article{shao2025route,
  title={Route-and-reason: Scaling large language model reasoning with reinforced model router},
  author={Shao, Chenyang and Liu, Xinyang and Lin, Yutang and Xu, Fengli and Li, Yong},
  journal={arXiv preprint arXiv:2506.05901},
  year={2025}
}

@inproceedings{zhang2026corea,
  title={Confidence-calibrated small-large language model collaboration for cost-efficient reasoning},
  author={Zhang, Chuang and Zhu, Zizhen and Wei, Yihao and Tian, Bing and Liu, Junyi and Wang, Henan and Xavier, Wang and Liu, Yaxiao},
  booktitle={Proceedings of the 19th Conference of the European Chapter of the Association for Computational Linguistics (Volume 1: Long Papers)},
  pages={4480--4501},
  year={2026}
}

@article{hendrycks2021math,
  title={Measuring mathematical problem solving with the math dataset},
  author={Hendrycks, Dan and Burns, Collin and Kadavath, Saurav and Arora, Akul and Basart, Steven and Tang, Eric and Song, Dawn and Steinhardt, Jacob},
  journal={arXiv preprint arXiv:2103.03874},
  year={2021}
}

@inproceedings{ding2024hybrid,
  title={Hybrid llm: Cost-efficient and quality-aware query routing},
  author={Ding, Dujian and Mallick, Ankur and Wang, Chi and Sim, Robert and Mukherjee, Subhabrata and R{\"u}hle, Victor and Lakshmanan, Laks and Awadallah, Ahmed H},
  booktitle={International Conference on Learning Representations},
  volume={2024},
  pages={41348--41366},
  year={2024}
}

@article{ding2025bestroute,
  title={Best-route: Adaptive llm routing with test-time optimal compute},
  author={Ding, Dujian and Mallick, Ankur and Zhang, Shaokun and Wang, Chi and Madrigal, Daniel and Garcia, Mirian Del Carmen Hipolito and Xia, Menglin and Lakshmanan, Laks VS and Wu, Qingyun and R{\"u}hle, Victor},
  journal={arXiv preprint arXiv:2506.22716},
  year={2025}
}

@inproceedings{yona2024uncertainty,
  title={Can large language models faithfully express their intrinsic uncertainty in words?},
  author={Yona, Gal and Aharoni, Roee and Geva, Mor},
  booktitle={Proceedings of the 2024 Conference on Empirical Methods in Natural Language Processing},
  pages={7752--7764},
  year={2024}
}

@article{gemma2025technical,
  title={Gemma 3 technical report},
  author={Kamath, Aishwarya and Ferret, Johan and Pathak, Shreya and Vieillard, Nino and Merhej, Ramona and Perrin, Sarah and Matejovicova, Tatiana and Ram{\'e}, Alexandre and Rivi{\`e}re, Morgane and others},
  journal={arXiv preprint arXiv:2503.19786},
  year={2025}
}

@article{xu2025phi4mini,
  title={Phi-4-mini-reasoning: Exploring the limits of small reasoning language models in math},
  author={Xu, Haoran and Peng, Baolin and Awadalla, Hany and Chen, Dongdong and Chen, Yen-Chun and Gao, Mei and Kim, Young Jin and Li, Yunsheng and Ren, Liliang and Shen, Yelong and others},
  journal={arXiv preprint arXiv:2504.21233},
  year={2025}
}

@article{trivedi2022musique,
  title={musique: Multihop questions via single-hop question composition},
  author={Trivedi, Harsh and Balasubramanian, Niranjan and Khot, Tushar and Sabharwal, Ashish},
  journal={Transactions of the Association for Computational Linguistics},
  volume={10},
  pages={539--554},
  year={2022},
}

@inproceedings{kokel2025acpbench,
  title={Acpbench: Reasoning about action, change, and planning},
  author={Kokel, Harsha and Katz, Michael and Srinivas, Kavitha and Sohrabi, Shirin},
  booktitle={Proceedings of the AAAI Conference on Artificial Intelligence},
  volume={39},
  pages={26559--26568},
  year={2025}
}

@article{woisetschlager2026mess+,
  title={MESS+: Dynamically Learned Inference-Time LLM Routing in Model Zoos with Service Level Guarantees},
  author={Woisetschl{\"a}ger, Herbert and Zhang, Ryan and Wang, Shiqiang and Jacobsen, Hans Arno},
  journal={Advances in Neural Information Processing Systems},
  volume={38},
  pages={54034--54067},
  year={2026}
}

@inproceedings{lightman2024let,
  title={Let's verify step by step},
  author={Lightman, Hunter and Kosaraju, Vineet and Burda, Yuri and Edwards, Harrison and Baker, Bowen and Lee, Teddy and Leike, Jan and Schulman, John and Sutskever, Ilya and Cobbe, Karl},
  booktitle={International Conference on Learning Representations},
  volume={2024},
  pages={39578--39601},
  year={2024}
}

@inproceedings{ong2025routellm,
  title={Routellm: Learning to route llms from preference data},
  author={Ong, Isaac and Almahairi, Amjad and Wu, Vincent and Chiang, Wei-Lin and Wu, Tianhao and Gonzalez, Joseph E and Kadous, Mohammed and Stoica, Ion},
  booktitle={International Conference on Learning Representations},
  volume={2025},
  pages={34433--34448},
  year={2025}
}

@article{wei2022chain,
  title={Chain-of-thought prompting elicits reasoning in large language models},
  author={Wei, Jason and Wang, Xuezhi and Schuurmans, Dale and Bosma, Maarten and Xia, Fei and Chi, Ed and Le, Quoc V and Zhou, Denny and others},
  journal={Advances in neural information processing systems},
  volume={35},
  pages={24824--24837},
  year={2022}
}

@inproceedings{she2025token,
  title={Token level routing inference system for edge devices},
  author={She, Jianshu and Zheng, Wenhao and Liu, Zhengzhong and Wang, Hongyi and Xing, Eric and Yao, Huaxiu and Ho, Qirong},
  booktitle={Proceedings of the 63rd Annual Meeting of the Association for Computational Linguistics (Volume 3: System Demonstrations)},
  pages={159--166},
  year={2025}
}

@inproceedings{su2026cp,
  title={Cp-router: An uncertainty-aware router between llm and lrm},
  author={Su, Jiayuan and Lin, Fulin and Feng, Zhaopeng and Zheng, Han and Wang, Teng and Xiao, Zhenyu and Zhao, Xinlong and Liu, Zuozhu and Cheng, Lu and Wang, Hongwei},
  booktitle={Proceedings of the AAAI Conference on Artificial Intelligence},
  volume={40},
  pages={33065--33073},
  year={2026}
}

@inproceedings{leng2025taming,
  title={Taming overconfidence in llms: Reward calibration in rlhf},
  author={Leng, Jixuan and Huang, Chengsong and Zhu, Banghua and Huang, Jiaxin},
  booktitle={International Conference on Learning Representations},
  volume={2025},
  pages={16484--16517},
  year={2025}
}

@inproceedings{ma2025kor,
  title={Kor-bench: Benchmarking language models on knowledge-orthogonal reasoning tasks},
  author={Ma, Kaijing and Du, Xeron and Wang, Yunran and Zhang, Haoran and Wen, Zhoufutu and Qu, Xingwei and Yang, Jian and Liu, Jiaheng and Liu, Minghao and Yue, Xiang and others},
  booktitle={International Conference on Learning Representations},
  volume={2025},
  pages={80062--80161},
  year={2025}
}

@article{chen2023frugalgpt,
  title={Frugalgpt: How to use large language models while reducing cost and improving performance},
  author={Chen, Lingjiao and Zaharia, Matei and Zou, James},
  journal={arXiv preprint arXiv:2305.05176},
  year={2023}
}

@inproceedings{gupta2024language,
  title={Language model cascades: Token-level uncertainty and beyond},
  author={Gupta, Neha and Narasimhan, Harikrishna and Jitkrittum, Wittawat and Rawat, Ankit Singh and Menon, Aditya Krishna and Kumar, Sanjiv},
  booktitle={International Conference on Learning Representations},
  volume={2024},
  pages={4147--4180},
  year={2024}
}

@article{qwen2024qwen25,
  title={Qwen2.5 Technical Report},
  author={Qwen and Yang, An and Yang, Baosong and Zhang, Beichen and Hui, Binyuan and Zheng, Bo and Yu, Bowen and Li, Chengyuan and Liu, Dayiheng and Huang, Fei and others},
  journal={arXiv preprint arXiv:2412.15115},
  year={2024}
}

@inproceedings{shao2025radialrouter,
  title={RadialRouter: Structured Representation for Efficient and Robust Large Language Models Routing},
  author={Jin, Ruihan and Shao, Pengpeng and Wen, Zhengqi and Wu, Jinyang and Feng, Mingkuan and Zhang, Shuai and Tao, Jianhua},
  booktitle={Findings of the Association for Computational Linguistics: EMNLP 2025},
  pages={14587--14600},
  year={2025},
  publisher={Association for Computational Linguistics}
}

@article{pan2026specreason,
  title={Specreason: Fast and accurate inference-time compute via speculative reasoning},
  author={Pan, Rui and Dai, Yinwei and Zhang, Zhihao and Oliaro, Gabriele and Jia, Zhihao and Netravali, Ravi},
  journal={Advances in Neural Information Processing Systems},
  volume={38},
  pages={12730--12749},
  year={2026}
}

@inproceedings{lee2026confidence,
  title={Confidence-guided stepwise model routing for cost-efficient reasoning},
  author={Lee, Sangmook and Kim, Dohyung and Koh, Hyukhun and Yang, Nakyeong and Jung, Kyomin},
  booktitle={Proceedings of the AAAI Conference on Artificial Intelligence},
  volume={40},
  pages={31483--31491},
  year={2026}
}

@article{kapoor2024large,
  title={Large language models must be taught to know what they don’t know},
  author={Kapoor, Sanyam and Gruver, Nate and Roberts, Manley and Collins, Katherine and Pal, Arka and Bhatt, Umang and Weller, Adrian and Dooley, Samuel and Goldblum, Micah and Wilson, Andrew G},
  journal={Advances in Neural Information Processing Systems},
  volume={37},
  pages={85932--85972},
  year={2024}
}

@inproceedings{liu2024can,
  title={Can llms learn uncertainty on their own? expressing uncertainty effectively in a self-training manner},
  author={Liu, Shudong and Li, Zhaocong and Liu, Xuebo and Zhan, Runzhe and Wong, Derek F and Chao, Lidia S and Zhang, Min},
  booktitle={Proceedings of the 2024 Conference on Empirical Methods in Natural Language Processing},
  pages={21635--21645},
  year={2024}
}

@inproceedings{xu2024sayself,
  title={Sayself: Teaching llms to express confidence with self-reflective rationales},
  author={Xu, Tianyang and Wu, Shujin and Diao, Shizhe and Liu, Xiaoze and Wang, Xingyao and Chen, Yangyi and Gao, Jing},
  booktitle={Proceedings of the 2024 Conference on Empirical Methods in Natural Language Processing},
  pages={5985--5998},
  year={2024}
}

@article{fu2026r2r,
  title={R2r: Efficiently navigating divergent reasoning paths with small-large model token routing},
  author={Fu, Tianyu and Ge, Yi and You, Yichen and Liu, Enshu and Yuan, Zhihang and Dai, Guohao and Yan, Shengen and Yang, Huazhong and Wang, Yu},
  journal={Advances in Neural Information Processing Systems},
  volume={38},
  pages={124108--124145},
  year={2026}
}

@inproceedings{song2025irt,
  title={Irt-router: Effective and interpretable multi-llm routing via item response theory},
  author={Song, Wei and Huang, Zhenya and Cheng, Cheng and Gao, Weibo and Xu, Bihan and Zhao, GuanHao and Wang, Fei and Wu, Runze},
  booktitle={Proceedings of the 63rd Annual Meeting of the Association for Computational Linguistics (Volume 1: Long Papers)},
  pages={15629--15644},
  year={2025}
}

@article{zheng2025citer,
  title={Citer: Collaborative inference for efficient large language model decoding with token-level routing},
  author={Zheng, Wenhao and Chen, Yixiao and Zhang, Weitong and Kundu, Souvik and Li, Yun and Liu, Zhengzhong and Xing, Eric P and Wang, Hongyi and Yao, Huaxiu},
  journal={arXiv preprint arXiv:2502.01976},
  year={2025}
}

@inproceedings{kwon2023efficient,
  title={Efficient memory management for large language model serving with pagedattention},
  author={Kwon, Woosuk and Li, Zhuohan and Zhuang, Siyuan and Sheng, Ying and Zheng, Lianmin and Yu, Cody Hao and Gonzalez, Joseph and Zhang, Hao and Stoica, Ion},
  booktitle={Proceedings of the 29th symposium on operating systems principles},
  pages={611--626},
  year={2023}
}

@inproceedings{wang2025mixllm,
  title={Mixllm: Dynamic routing in mixed large language models},
  author={Wang, Xinyuan and Liu, Yanchi and Cheng, Wei and Zhao, Xujiang and Chen, Zhengzhang and Yu, Wenchao and Fu, Yanjie and Chen, Haifeng},
  booktitle={Proceedings of the 2025 Conference of the Nations of the Americas Chapter of the Association for Computational Linguistics: Human Language Technologies (Volume 1: Long Papers)},
  pages={10912--10922},
  year={2025}
}

@article{zhu2024distilling,
  title={Distilling mathematical reasoning capabilities into small language models},
  author={Zhu, Xunyu and Li, Jian and Liu, Yong and Ma, Can and Wang, Weiping},
  journal={Neural Networks},
  volume={179},
  pages={106594},
  year={2024},
  publisher={Elsevier}
}

@article{akhauri2025splitreason,
  title={Splitreason: Learning to offload reasoning},
  author={Akhauri, Yash and Fei, Anthony and Chang, Chi-Chih and AbouElhamayed, Ahmed F and Li, Yueying and Abdelfattah, Mohamed S},
  journal={arXiv preprint arXiv:2504.16379},
  year={2025}
}

@inproceedings{bakman2024mars,
  title={MARS: Meaning-aware response scoring for uncertainty estimation in generative LLMs},
  author={Bakman, Yavuz Faruk and Yaldiz, Duygu Nur and Buyukates, Baturalp and Tao, Chenyang and Dimitriadis, Dimitrios and Avestimehr, Salman},
  booktitle={Proceedings of the 62nd Annual Meeting of the Association for Computational Linguistics (Volume 1: Long Papers)},
  pages={7752--7767},
  year={2024}
}

@inproceedings{li2025small,
  title={Small models struggle to learn from strong reasoners},
  author={Li, Yuetai and Yue, Xiang and Xu, Zhangchen and Jiang, Fengqing and Niu, Luyao and Lin, Bill Yuchen and Ramasubramanian, Bhaskar and Poovendran, Radha},
  booktitle={Findings of the Association for Computational Linguistics: ACL 2025},
  pages={25366--25394},
  year={2025}
}

@article{lin2023generating,
  title={Generating with confidence: Uncertainty quantification for black-box large language models},
  author={Lin, Zhen and Trivedi, Shubhendu and Sun, Jimeng},
  journal={arXiv preprint arXiv:2305.19187},
  year={2023}
}

@article{chuang2024learning,
  title={Learning to route llms with confidence tokens},
  author={Chuang, Yu-Neng and Sarma, Prathusha Kameswara and Gopalan, Parikshit and Boccio, John and Bolouki, Sara and Hu, Xia and Zhou, Helen},
  journal={arXiv preprint arXiv:2410.13284},
  year={2024}
}

@inproceedings{shah2025select,
  title={Select-Then-Route: Taxonomy Guided Routing for LLMs},
  author={Shah, Soham and Shridhar, Kumar},
  booktitle={Proceedings of the 2025 Conference on Empirical Methods in Natural Language Processing: Industry Track},
  pages={425--441},
  year={2025}
}

@article{havrilla2024glore,
  title={Glore: When, where, and how to improve llm reasoning via global and local refinements},
  author={Havrilla, Alex and Raparthy, Sharath and Nalmpantis, Christoforus and Dwivedi-Yu, Jane and Zhuravinskyi, Maksym and Hambro, Eric and Raileanu, Roberta},
  journal={arXiv preprint arXiv:2402.10963},
  year={2024}
}

@article{kapoor2026trim,
  title={TRIM: Hybrid inference via targeted stepwise routing in multi-step reasoning tasks},
  author={Kapoor, Vansh and Gupta, Aman and Chen, Hao and Beniwal, Anurag and Huang, Jing and Kumar, Aviral},
  journal={arXiv preprint arXiv:2601.10245},
  year={2026}
}

@inproceedings{fernandez2026radar,
  title={Radar: Reasoning-ability and difficulty-aware routing for reasoning llms},
  author={Fernandez, Nigel Steven and Kveton, Branislav and Rossi, Ryan and Lan, Andrew and Wang, Jack},
  booktitle={International Conference on Learning Representations},
  volume={2026},
  pages={109429--109457},
  year={2026}
}

@article{liao2025reward,
  title={Reward-guided speculative decoding for efficient llm reasoning},
  author={Liao, Baohao and Xu, Yuhui and Dong, Hanze and Li, Junnan and Monz, Christof and Savarese, Silvio and Sahoo, Doyen and Xiong, Caiming},
  journal={arXiv preprint arXiv:2501.19324},
  year={2025}
}
\bibliographystyle{iclr2027_conference}

\clearpage
\begin{center}
    \textbf{\Large Appendix}
\end{center}

\appendix
\section{Additional Experimental Details}
\subsection{Action Quality Estimation for Threshold Adaptation}
\label{app:calibration}

During offline calibration, we use an independent calibration set $D_{\mathrm{cal}}$ to estimate the expected quality of each candidate action. For each query $x_q$, the SLM generates an initial response, and the Risk Estimation Module produces global and local risk scores. We then construct candidate outputs for direct SLM response $A_S$, local revision $A_{\mathrm{local}}$, and full LLM regeneration $A_L$. For $A_{\mathrm{local}}$, the LLM receives the original query and the preserved reasoning prefix $s_{<j_h}$ preceding the first high-risk step $j_h$. The triggering step and all subsequent SLM-generated steps are withheld. The LLM generates a continuation, which is concatenated with the preserved prefix to form the revised response. For $A_L$, the LLM answers the original query independently.

For each action identifier $a\in\{S,\mathrm{local},L\}$, we evaluate the output of $A_a$ against the ground-truth answer in the calibration set. For datasets with an unambiguous reference answer, we use exact-match scoring and assign an action-level quality score $q_a(x_q)\in\{0,1\}$, where $q_a(x_q)=1$ if the extracted answer matches the ground truth after dataset-specific normalization, and $q_a(x_q)=0$ otherwise. For mathematical reasoning tasks, we extract the final answer, preferentially considering the content enclosed by the \texttt{\textbackslash boxed\{\}} format, normalize equivalent answer forms, and then perform equivalence checking. For multiple-choice and rule-based reasoning tasks, the final prediction is extracted according to the dataset-specific answer format and compared with the reference answer or answer index. When exact-match evaluation is unavailable for an open-ended task, an LLM judge produces a normalized continuous quality score in $[0,1]$. All action-level quality scores are clipped to $[0,1]$.

The calibrated expected quality of each action is then estimated by averaging its action-level quality scores over the calibration set:
\begin{equation}
\hat{g}_a
=
\frac{1}{|D_{\mathrm{cal}}|}
\sum_{x_q\in D_{\mathrm{cal}}} q_a(x_q),
\qquad
a\in\{S,\mathrm{local},L\}.
\end{equation}
The resulting estimates $\hat{g}_S$, $\hat{g}_{\mathrm{local}}$, and $\hat{g}_L$ correspond to directly returning the SLM response, performing local revision, and invoking the LLM for independent re-answering, respectively. These calibrated quality estimates remain fixed during inference and are subsequently used by the online threshold-gating module.

Before inference, we derive the target quality $\gamma$ from the desired LLM invocation rate $\rho\in[0,1]$ and the calibrated action qualities. We first compute the mean quality of the two escalation actions as $\bar{g}_{\mathrm{esc}}=(\hat{g}_{\mathrm{local}}+\hat{g}_L)/2$. The expected mixture quality is then
\begin{equation}
g_{\mathrm{mix}}
=
(1-\rho)\hat{g}_S+\rho\bar{g}_{\mathrm{esc}}.
\end{equation}
The target quality is computed as
\begin{equation}
\gamma
=
\operatorname{clip}
\left(
\gamma_{\mathrm{base}}
+\beta(g_{\mathrm{mix}}-\gamma_{\mathrm{base}}),
0,1
\right),
\end{equation}
where $\gamma_{\mathrm{base}}=0.75$ is the default base quality target and $\beta=1.0$ is the default adjustment coefficient. This construction translates the desired level of LLM usage into a quality target for gating. Once initialized, $\gamma$ remains fixed during inference.

At inference round $t$, let $a_t\in\{S,\mathrm{local},L\}$ identify the selected action $A_{a_t}$. The quality estimate used for threshold adaptation is
\begin{equation}
g_t=\hat{g}_{a_t}.
\end{equation}
Thus, each round uses the calibrated expected quality of the specific action selected by the policy.

We initialize the quality deficit as $Q_0=0$ and update it after each round:
\begin{equation}
Q_{t+1}=Q_t+\gamma-g_t.
\end{equation}
The state $Q_t$ accumulates the difference between the target quality and the calibrated expected qualities of previously selected actions. Negative values indicate a cumulative quality surplus relative to the target.

Starting from an initial confidence threshold $\tau_0\in[0,1]$, the threshold for the next query is updated as
\begin{equation}
\tau_{t+1}
=
\operatorname{clip}
\left(
\tau_t+\lambda Q_{t+1},
0,1
\right),
\end{equation}
where $\lambda>0$ controls the update rate. A positive $Q_{t+1}$ increases the threshold and makes SLM acceptance more conservative, whereas a negative $Q_{t+1}$ decreases it, subject to clipping. Consequently, $\rho$ specifies a computation preference through the target quality, while the realized LLM invocation rate is determined by the gating and routing decisions.

\subsection{RADA Inference Procedure}
Algorithm~\ref{alg:rada} summarizes one inference round of RADA, including risk estimation, action selection, and threshold adaptation. After selecting an action, RADA uses its calibrated expected quality to update the quality deficit and decision threshold for the next query. 

\begin{algorithm}[t]
\caption{Risk-Aware Dynamic Action Allocation (RADA)}
\label{alg:rada}

\begin{algorithmic}[1]

\Require Query $x_t$, SLM $M_S$, LLM $M_L$, risk estimator $R$, current state $(\tau_t,Q_t)$
\Require Routing parameters $\eta,w,\epsilon,\mathcal{C}_{\mathrm{struct}}$; gating parameters $\gamma,\lambda$
\Require Calibrated quality estimates $\hat{g}_S,\hat{g}_{\mathrm{local}},\hat{g}_L$
\Ensure Final response $O_t$ and updated state $(\tau_{t+1},Q_{t+1})$

\State Generate SLM response and reasoning steps:
$O_S,\{s_j\}_{j=1}^{m}\leftarrow M_S(x_t)$
\State Retain intermediate states $d$ and token probability distributions $\{p_n\}$

\State Assign reasoning roles:
$\{c_j\}_{j=1}^{m}\leftarrow
\mathrm{RoleAssign}(M_S,\{s_j\}_{j=1}^{m})$

\State Estimate global and local risks:
\Statex \hspace{\algorithmicindent}
$(\hat{r}_{\mathrm{global}},\{\hat{r}_j\}_{j=1}^{m})
\leftarrow
R(x_t,d,O_S,\{(s_j,c_j)\}_{j=1}^{m},\{p_n\})$

\State $\mathrm{conf}_t\leftarrow1-\hat{r}_{\mathrm{global}}$

\If{$\mathrm{conf}_t>\tau_t$}
    \State $a_t\leftarrow S,\quad O_t\leftarrow O_S$
\Else
    \State $\pi_j\leftarrow
    \hat{r}_j/(\sum_{k=1}^{m}\hat{r}_k+\epsilon),
    \quad j=1,\ldots,m$

    \State $H_r\leftarrow
    -\frac{1}{\log m}\sum_{j=1}^{m}\pi_j\log\pi_j$

    \State $C_w\leftarrow
    \max_{\substack{1\leq a\leq b\leq m\\b-a+1\leq w}}
    \sum_{j=a}^{b}\pi_j$

    \State $j^*\leftarrow\arg\max_j\hat{r}_j$

    \If{$H_r<0.5 \land C_w>0.6
    \land c_{j^*}\notin\mathcal{C}_{\mathrm{struct}}$}
        \State $j_h\leftarrow\min\{j:\hat{r}_j>\eta\}$
        \State $s_{<j_h}\leftarrow[s_1,\ldots,s_{j_h-1}]$
        \State $a_t\leftarrow\mathrm{local}$
        \State $O_t\leftarrow
        s_{<j_h}\oplus M_L(x_t,s_{<j_h})$
    \Else
        \State $a_t\leftarrow L,\quad O_t\leftarrow M_L(x_t)$
    \EndIf
\EndIf

\State $g_t\leftarrow\hat{g}_{a_t}$
\State $Q_{t+1}\leftarrow Q_t+\gamma-g_t$
\State $\tau_{t+1}\leftarrow
\operatorname{clip}(\tau_t+\lambda Q_{t+1},0,1)$

\State \Return $O_t,\tau_{t+1},Q_{t+1}$

\end{algorithmic}
\end{algorithm}

\subsection{Baselines}
\label{app:baselines}
\textbf{SpecReason}~\citep{pan2026specreason} is an inference acceleration framework that reduces the latency of large reasoning model (LRM) inference through speculative reasoning. The key idea is to leverage a lightweight reasoning model to generate intermediate reasoning steps, while reserving the stronger base model for evaluating and correcting these speculative steps. Specifically, SpecReason decomposes the reasoning process into individual steps, where the small model first proposes a candidate step and the base model assigns a utility score to determine whether the step can be accepted. If the generated step satisfies a predefined acceptance threshold, the system continues reasoning with the small model; otherwise, the base model regenerates the step. By exploiting the semantic flexibility of intermediate reasoning steps rather than requiring exact token-level agreement, SpecReason achieves an improved accuracy–latency trade-off compared with directly using the base model.

\textbf{COREA}~\citep{zhang2026corea} is a confidence-calibrated SLM-LLM collaboration framework designed to achieve an effective accuracy–cost trade-off during reasoning. The key idea is to enable a small language model (SLM) to estimate its own capability and selectively defer challenging queries to a more powerful large language model (LLM). Specifically, given an input query, the SLM first generates reasoning steps, the final answer, and a verbalized confidence score. If the confidence score exceeds a predefined threshold, the SLM output is directly accepted; otherwise, the query is forwarded to the LLM for further reasoning. To improve the reliability of confidence estimation, COREA introduces a reinforcement learning-based confidence calibration strategy, where the SLM is optimized with a composite reward consisting of correctness, output format, and confidence calibration rewards. By aligning the predicted confidence with the actual answer correctness, COREA enables more reliable routing decisions and reduces unnecessary LLM calls while maintaining competitive reasoning performance.

\textbf{STEER}~\citep{lee2026confidence} is a confidence-guided step-wise model routing framework that dynamically allocates reasoning steps between smaller and larger language models to achieve cost-efficient reasoning. Different from traditional query-level routing strategies that decide the model before generating the whole response, STEER performs fine-grained routing at each reasoning step. Specifically, it first estimates the confidence of the smaller model using logit-based token confidence, and then aggregates token-level confidence into step-level confidence. A Gaussian Mixture Model (GMM) is further employed to separate confident and uncertain reasoning states, where the posterior probability determines whether the next reasoning step should be generated by the small model or delegated to the large model. By avoiding additional trained routers or external reward models, STEER provides a domain-agnostic and training-free routing mechanism.

\textbf{Reproduction of Baselines.} Since different papers adopt different prompts, model versions, and inference configurations, directly comparing reported numbers may introduce unfairness. Therefore, all baselines are reproduced under our unified evaluation protocol, including the same model checkpoints, prompting strategy, generation settings, and evaluation pipeline. Our reproduced results may differ from those reported in original papers due to these implementation differences. We therefore focus on relative comparison under the same implementation setting rather than directly comparing absolute numbers from different experimental protocols.

\subsection{Additional Experiments}

\textbf{Performance–Cost Trade-off under Different LLM Invocation Rates.}

We further investigate the impact of different expected LLM invocation rates on the actual LLM usage, accuracy, and computational cost. As shown in Table~\ref{tab:gamma}, the actual LLM invocation rate closely follows the predefined expected usage level while being adaptively determined by the gating mechanism. Specifically, when the expected LLM invocation rates are set to 10\%, 30\%, 50\%, 70\%, and 90\%, the corresponding actual LLM invocation rates are 10.80\%, 29.00\%, 50.00\%, 70.00\%, and 88.20\%, respectively. As the expected LLM usage increases, the accuracy consistently improves from 71.80\% to 84.60\%, while the FLOPs increase from 7.34 to 18.28. These results demonstrate that RADA provides an intuitive computation control mechanism through the expected LLM usage level, while adaptively balancing reasoning accuracy and inference cost through dynamic risk-aware gating.

\begin{table}[t]
\caption{Analysis of LLM invocation rate and performance-cost trade-off under different expected LLM\%. Following Table~\ref{tab:loss_weight}, the risk estimator is retrained on a randomly sampled subset of 450 examples from the original training split before evaluation.}
\label{tab:gamma}

\begin{center}

\small
\setlength{\tabcolsep}{6pt}
\renewcommand{\arraystretch}{1.1}

\begin{tabular}{ccccc}
\toprule
\textbf{Expected LLM (\%)} &
\textbf{Actual LLM (\%)} &
\textbf{ACC}$\uparrow$ &
\textbf{FLOPs}$\downarrow$ &
\textbf{A/F}$\uparrow$ \\
\midrule

0\%   & 0\%      & 71.80 & 7.34  & 9.79 \\
10\%  & 10.80\%  & 72.80 & 9.07  & 8.03 \\
30\%  & 29.00\%  & 75.00 & 12.53 & 5.99 \\
50\%  & 50.00\%  & 77.00 & 14.64 & 5.26 \\
70\%  & 70.00\%  & 79.20 & 16.01 & 4.95 \\
90\%  & 88.20\%  & 82.20 & 17.64 & 4.66 \\
100\% & 100\%    & 84.60 & 18.28 & 4.63 \\

\bottomrule
\end{tabular}

\end{center}

\end{table}

\textbf{Effectiveness Analysis of Dynamic Threshold Gating.}
To evaluate the effectiveness of the dynamic threshold gating module, as shown in Table~\ref{tab:threshold_ablation}, we compare it with two static threshold strategies under the same model configuration and inference budget. The first static strategy uses the same initial threshold $\tau_0$ as the dynamic approach but keeps it fixed throughout inference. The second static strategy calibrates the threshold on the test dataset to obtain a fixed threshold optimized for the current data distribution. Experimental results show that dynamic threshold gating achieves the best overall performance and provides a better accuracy--computation trade-off. Compared with the fixed initial threshold strategy, dynamic threshold gating improves accuracy from 72.60\% to 75.80\% and reduces FLOPs from 13.43 to 13.30. Although the test-calibrated static threshold achieves comparable performance, it requires additional adaptation to the target data distribution and results in a higher LLM invocation ratio. In contrast, dynamic threshold gating adaptively adjusts the escalation boundary based on historical quality feedback, enabling more effective SLM--LLM computation allocation without requiring test-set-specific calibration. These results demonstrate the effectiveness of the proposed module in dynamic reasoning scenarios.

\begin{table}[t]
\caption{Effectiveness analysis of dynamic threshold gating. Following Table~\ref{tab:loss_weight}, the risk estimator is retrained on a randomly sampled subset of 450 examples from the original training split before evaluation.}
\label{tab:threshold_ablation}

\begin{center}

\small
\setlength{\tabcolsep}{5pt}
\renewcommand{\arraystretch}{1.1}

\begin{tabular}{lcccccc}
\toprule
\textbf{Method}
& \textbf{Acc}$\uparrow$
& \textbf{FLOPs}$\downarrow$
& \textbf{A/F}$\uparrow$
& \textbf{S (\%)}
& \textbf{L (\%)}
& \textbf{$C_{\textit{lite}}$ (\%)}
\\
\midrule

Dynamic Threshold Gating (Ours)
& 75.80
& 13.30
& 5.70
& 47.0
& 32.8
& 20.2
\\

Static Threshold Gating
& 72.60
& 13.43
& 5.41
& 53.4
& 30.2
& 16.4
\\

Static Threshold Gating
(Dataset-Calibrated)
& 75.00
& 13.37
& 5.61
& 40.0
& 35.4
& 24.6
\\

\bottomrule
\end{tabular}

\end{center}

\end{table}

\textbf{Sensitivity Analysis of Contiguous Risk Window Size.} To investigate the impact of the maximum window length $w$ used to compute $C_w$ in the Action Routing Policy, we conduct a sensitivity analysis under the same evaluation setting as Table~\ref{tab:loss_weight}, with a fixed 60\% expected LLM invocation rate. Since this analysis requires repeated evaluations with different window configurations, we regenerate the responses of both SLM and LLM using the same temperature of 0.7 rather than directly reusing previous outputs. Therefore, the absolute accuracy values may differ slightly from those reported in the main experiments, while all compared configurations are evaluated under the same protocol for a fair comparison.

The window size $w$ determines the maximum span over which local risk weights are aggregated to compute $C_w$. Smaller windows capture risk concentrated within shorter spans, whereas larger windows aggregate risk over more reasoning steps and affect the selection between local revision and full regeneration. As shown in Table~\ref{tab:window_size}, RADA maintains relatively stable performance across the evaluated window sizes. The setting $w=5$ achieves the highest accuracy and A/F ratio and is adopted as the default configuration.

\begin{table}[t]
\caption{Sensitivity analysis of contiguous risk window size on MATH500.}
\label{tab:window_size}

\begin{center}

\small
\setlength{\tabcolsep}{10pt}
\renewcommand{\arraystretch}{1.15}

\begin{tabular}{c|ccc}
\toprule
\textbf{$w$}
& \textbf{Acc}$\uparrow$
& \textbf{FLOPs}$\downarrow$
& \textbf{A/F}$\uparrow$
\\
\midrule

3 & 77.00 & 14.03 & 5.49 \\
4 & 77.20 & 14.10 & 5.48 \\
5 & \textbf{78.20} & 14.04 & \textbf{5.57} \\
6 & 77.40 & 14.04 & 5.51 \\
7 & 77.60 & \textbf{14.01} & 5.54 \\

\bottomrule
\end{tabular}

\end{center}

\end{table}

\textbf{Query-Order Sensitivity Analysis.}
Since the Dynamic Threshold Gating Module maintains a cumulative quality deficit across sequentially processed queries, the query order may affect the evolution of the gating threshold and the resulting action allocation. To investigate this effect, we conduct five-seed permutation experiments on MATH500, ACPBench, MuSiQue, and KOR-Bench. Specifically, we fix all model-generated outputs and randomly shuffle only the query order using five seeds (101, 202, 303, 404, and 505), thereby isolating the effect of query ordering from generation randomness.

\begin{figure}[t]
    \centering
    \includegraphics[width=\linewidth]{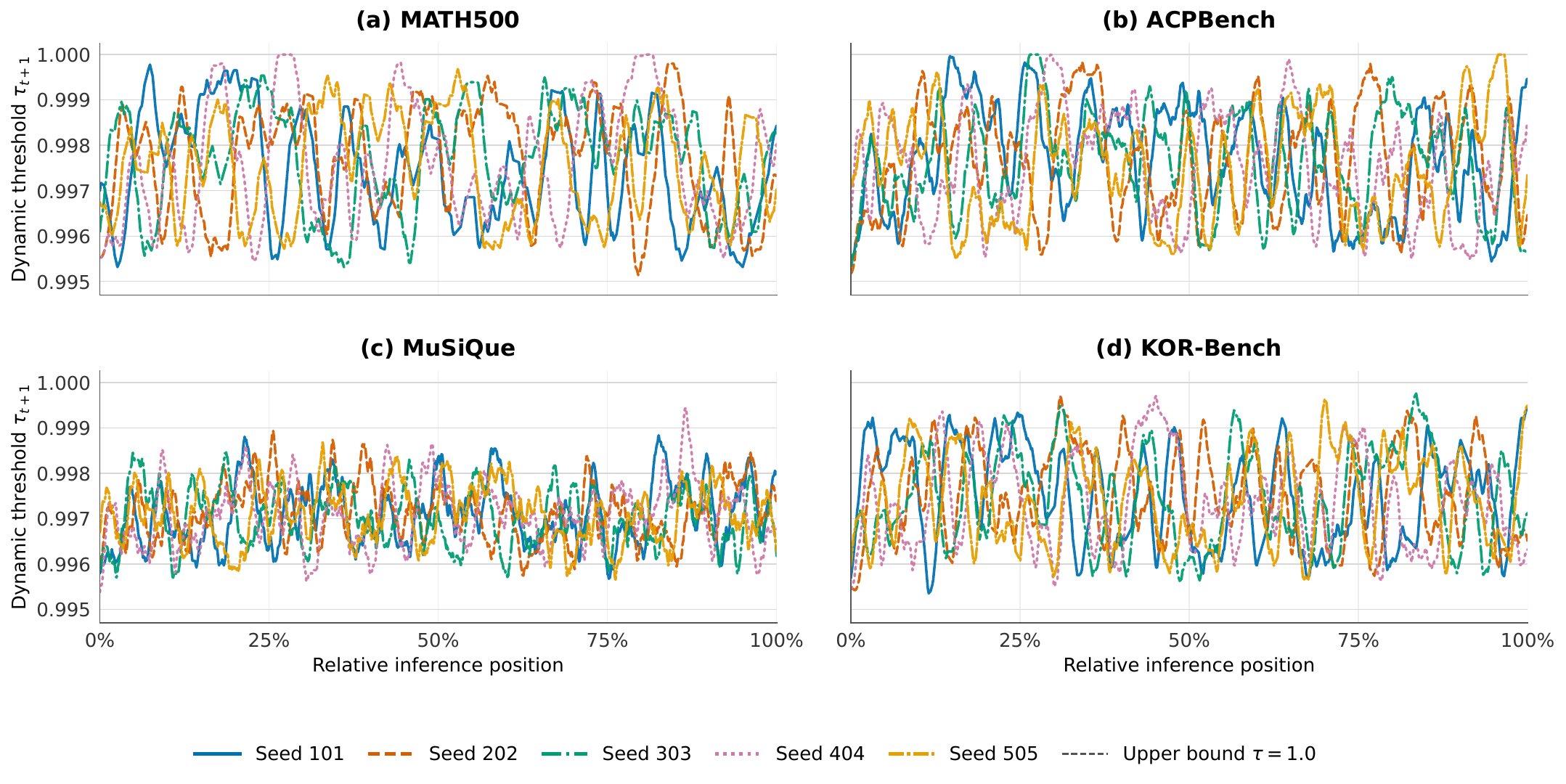}
    \caption{Dynamic threshold trajectories under five different query-order permutations on four reasoning benchmarks.}
    \label{fig:query_order}
\end{figure}

As shown in Fig.~\ref{fig:query_order}, different query permutations lead to different local threshold trajectories across all four benchmarks. Nevertheless, the thresholds fluctuate mainly within a narrow range of 0.995--1.000, with intermittent saturation at the upper bound. To further characterize this behavior, we record the first query at which the threshold reaches 1.0 and the longest consecutive interval during which it remains at this value. As reported in Table~\ref{tab:query_order}, both the onset and duration of upper-bound saturation vary across query permutations. However, the threshold does not remain permanently fixed at the upper bound.

In addition, the aggregate performance remains stable across the five query permutations. As reported in Table~\ref{tab:query_order}, the accuracy standard deviations are only 0.30, 0.23, 0.16, and 0.22 percentage points on MATH500, ACPBench, MuSiQue, and KOR-Bench, respectively. The corresponding FLOPs ranges are 14.02--14.06, 10.30--10.39, 2.29--2.31, and 5.50--5.65. The average proportions of the three actions also remain relatively stable across permutations, with the largest within-benchmark variation in any action proportion being only 2.80 percentage points. Overall, these results show that although query ordering affects individual threshold trajectories and upper-bound behavior, RADA maintains stable aggregate accuracy, computational cost, and action allocation under different query orders.

\begin{table*}[t]
\centering
\small
\caption{Quantitative results of query-order sensitivity analysis across five random seeds. Accuracy is reported as mean $\pm$ standard deviation, FLOPs as the minimum--maximum range, and action proportions as the five-seed averages. The first upper-bound hit and longest consecutive run indicate the query positions at which $\tau=1$ is first reached and the maximum duration for which it remains at this value, respectively.}
\label{tab:query_order}
\resizebox{\textwidth}{!}{
\begin{tabular}{lcccccc}
\toprule
Benchmark & Accuracy (\%) & FLOPs & SLM / Full / Local (\%) & First $\tau=1$ (Query) & Longest $\tau=1$ Run (Queries) \\
\midrule
MATH500
& $80.36 \pm 0.30$ & 14.02--14.06
& 43.56 / 40.08 / 16.36 & 20--97 & 3--18 \\

ACPBench
& $58.93 \pm 0.23$ & 10.30--10.39
& 41.36 / 44.58 / 14.07 & 11--52 & 13--29 \\

MuSiQue
& $30.20 \pm 0.16$ & 2.29--2.31
& 39.31 / 48.68 / 12.01 & 13--141 & 5--10 \\

KOR-Bench
& $38.42 \pm 0.22$ & 5.50--5.65
& 39.92 / 46.36 / 13.72 & 20--37 & 3--8 \\
\bottomrule
\end{tabular}
}
\end{table*}

\textbf{Generation Randomness Analysis.}
To further investigate the robustness of RADA to generation randomness, we conduct additional experiments on MATH500 by varying both the generation random seeds and the query orders. Specifically, we evaluate RADA using five different seeds (101, 202, 303, 404, and 505), with both the model generation process and the query ordering randomized.

\begin{figure}[t]
    \centering
    \includegraphics[width=\linewidth]{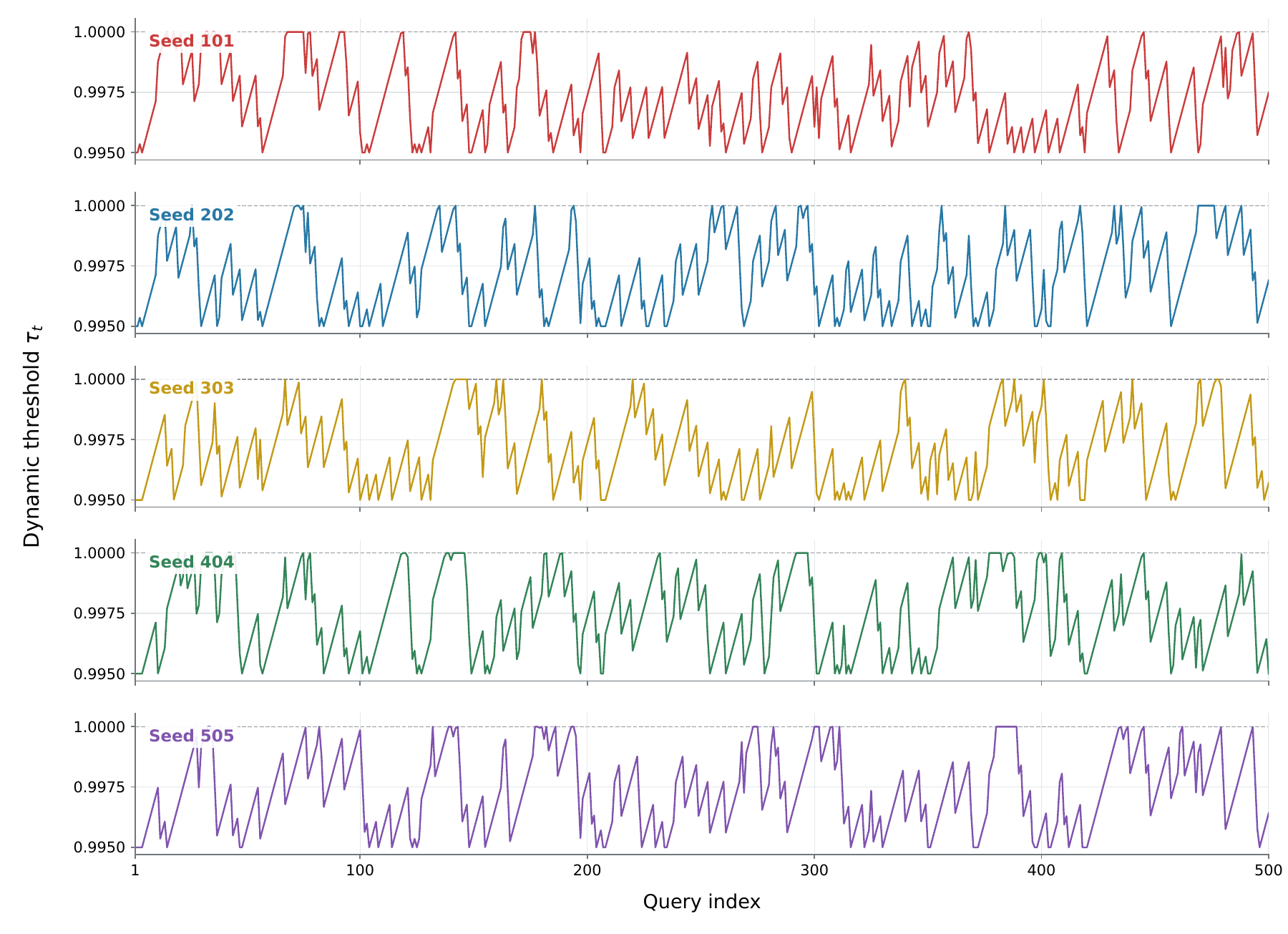}
    \caption{Dynamic threshold trajectories under five different random seeds on MATH500 with randomized generation and query ordering.}
    \label{fig:generation_randomness}
\end{figure}

As illustrated in Fig.~\ref{fig:generation_randomness}, the dynamic threshold exhibits fluctuations across different random seeds throughout the inference process. Despite these variations, the threshold trajectories remain within a narrow range close to the upper bound, generally between 0.995 and 1.000. This suggests that the combined randomization of generation and query ordering does not introduce substantial instability into the adaptive gating mechanism.

We further evaluate the aggregate performance across the five runs. As reported in Table~\ref{tab:generation_randomness}, RADA achieves an average accuracy of 80.36\% with a standard deviation of only 0.26 percentage points. These results provide additional evidence that RADA maintains stable performance under the tested generation and query-order randomizations, indicating that its overall behavior is not overly sensitive to the random variations considered in this experiment.

\begin{table}[t]
\centering
\small
\caption{Detailed results of generation randomness analysis on MATH500 across five random seeds. Best and second-best results are highlighted in bold and underlined, respectively.}
\label{tab:generation_randomness}
\begin{tabular}{cccccccc}
\toprule
Dataset & Seed & ACC (\%) & FLOPs & A/F & S (\%) & L (\%) & $C_{\mathrm{lite}}$ (\%) \\
\midrule
\multirow{5}{*}{MATH500}
& 101 & \textbf{80.60} & 14.04 & \textbf{5.74} & 43.60 & 40.60 & 15.80 \\
& 202 & \underline{80.00} & \underline{14.06} & \underline{5.69} & 43.60 & 40.20 & 16.20 \\
& 303 & 80.20 & 14.04 & 5.71 & 43.60 & 41.40 & 15.00 \\
& 404 & 80.40 & \textbf{14.03} & 5.73 & 43.40 & 41.00 & 15.60 \\
& 505 & \textbf{80.60} & \underline{14.06} & 5.73 & 44.00 & 42.60 & 13.40 \\
\midrule
\multicolumn{2}{c}{Mean}
& 80.36 & 14.05 & 5.72 & 43.64 & 41.16 & 15.20 \\
\multicolumn{2}{c}{Std.}
& 0.24 & 0.01 & 0.02 & 0.20 & 0.88 & 1.02 \\
\bottomrule
\end{tabular}
\end{table}

\textbf{Paired Confidence Interval Analysis.}
To further assess the statistical reliability of the performance difference between RADA and STEER, we conduct instance-level paired comparisons on ACPBench across five random seeds. For each seed, both methods are evaluated on the same 900 test instances. We record the numbers of instances correctly solved by both methods, incorrectly solved by both methods, and uniquely solved by either method. Based on these paired outcomes, we calculate the 95\% confidence intervals (CIs) for the paired accuracy differences (RADA $-$ STEER), as reported in Table~\ref{tab:paired_ci}.

As shown in Table~\ref{tab:paired_ci}, all five confidence intervals contain zero, indicating that the observed accuracy differences are not statistically significant at the 95\% confidence level. Although STEER achieves slightly higher accuracy than RADA in these paired comparisons, the differences remain small across all five seeds. This result provides a more direct assessment of the per-instance performance differences than run-to-run standard deviations, while suggesting that the observed performance gap on ACPBench should be interpreted with caution.

\begin{table}[t]
\centering
\small
\caption{Instance-level paired comparison between RADA and STEER on ACPBench across five random seeds. The 95\% confidence intervals (CIs) are reported in percentage points (pp).}
\label{tab:paired_ci}
\begin{tabular}{ccccccc}
\toprule
Seed & Total & Only RADA & Only STEER & Both Correct & Both Incorrect & 95\% CI (pp) \\
\midrule
101 & 900 & 25 & 29 & 507 & 339 & $[-2.05, 1.16]$ \\
202 & 900 & 30 & 31 & 498 & 341 & $[-1.81, 1.59]$ \\
303 & 900 & 29 & 32 & 500 & 339 & $[-2.04, 1.37]$ \\
404 & 900 & 28 & 32 & 502 & 338 & $[-2.13, 1.24]$ \\
505 & 900 & 26 & 32 & 507 & 335 & $[-2.33, 0.99]$ \\
\bottomrule
\end{tabular}
\end{table}

\subsection{Prompts}

We provide the complete prompts used in our experiments. Different prompts are
designed for mathematical reasoning, broader reasoning, and local revision
according to the requirements of each task.

\subsubsection{Mathematical Reasoning Prompt}

The same prompt template is applied to MATH500, OmniMath, and AIME for both
SLM-only generation and LLM independent answering.

\textbf{System Prompt}

\begin{quote}
\small
\ttfamily
Reason with the fewest steps sufficient to verify the answer; do not restate
the problem, explore alternatives, or repeat checks. Put the final answer within
\textbackslash boxed\{\} and stop.
\end{quote}

\textbf{User Prompt}

\begin{quote}
\small
\ttfamily
\{QUESTION\}
\end{quote}

\subsubsection{Broader Reasoning Prompts}

We use dataset-specific prompts to accommodate different input formats and
answer requirements.

\textbf{ACPBench}

\textbf{System Prompt}

\begin{quote}
\small
\ttfamily
Reason with only the decisive steps; do not restate the problem, explore
alternatives, or repeat checks. Put the final answer within
\textbackslash boxed\{\} and stop. Choose between 'A', 'B', 'C', or 'D'.
\end{quote}

\textbf{User Prompt}

\begin{quote}
\small
\ttfamily
\{QUESTION\_AND\_OPTIONS\}
\end{quote}

\textbf{MuSiQue}

\textbf{System Prompt}

\begin{quote}
\small
\ttfamily
Reason with the fewest steps sufficient to verify the answer; do not restate
the problem, explore alternatives, or repeat checks. Put the final answer
within \textbackslash boxed\{\} and stop.
\end{quote}

\textbf{User Prompt}

\begin{quote}
\small
\ttfamily
\{CONTEXT\_AND\_QUESTION\}
\end{quote}

\textbf{KOR-Bench}

\textbf{System Prompt}

\begin{quote}
\small
\ttfamily
Follow the stated rules exactly using only the decisive steps; do not restate
the problem, explore alternatives, or repeat checks. Put only the final answer
in double square brackets like [[answer]] and stop.
\end{quote}

\textbf{User Prompt}

\begin{quote}
\small
\ttfamily
\{RULES\_AND\_QUESTION\}
\end{quote}

\subsubsection{Local Revision Prompts}

For local revision, the LLM receives the original query, the detected risk boundary, and the reliable reasoning prefix before this boundary. The risky step and all subsequent small-model reasoning steps are hidden. The LLM then reconstructs the continuation from the risk boundary while preserving the reliable prefix.

\textbf{Mathematical Reasoning}

\textbf{User Prompt}

\begin{quote}
\small
\ttfamily
You are performing local revision of a mathematical draft answer.

Continue from the supplied reliable prefix; do not solve the whole problem
independently from scratch.

The triggering high-risk step and every later small-model step are intentionally
hidden. Do not infer or quote that hidden text.

The reliable prefix is fixed and must remain unchanged.

Starting at the blocked boundary, produce only the minimum corrected continuation
needed to reach the answer.

Return a concise locally revised solution and put the final answer in
\textbackslash boxed\{\}.

\{PRECISION\_INSTRUCTION\}

Use the fewest steps sufficient to verify the answer; do not explore alternatives
or repeat checks.

\{FINAL\_ANSWER\_INSTRUCTION\}

[User Query]

\{QUESTION\}

[Blocked Risk Boundary]

First blocked high-risk step index: \{BOUNDARY\_INDEX\}

Local risk threshold: \{LOCAL\_THRESHOLD\}

Blocked step count: \{BLOCKED\_STEP\_COUNT\}

Boundary role: \{BOUNDARY\_ROLE\}

Boundary risk: \{BOUNDARY\_RISK\}

[Reliable Prefix: fixed context; do not modify or reproduce]

\{RELIABLE\_PREFIX\}

[Continuation Boundary]

Resume immediately after the reliable prefix. The triggering step and all
downstream small-model text are unavailable by design.

[Local Revision]
\end{quote}

\textbf{Broader Reasoning}

\textbf{User Prompt}

\begin{quote}
\small
\ttfamily
You are performing local revision of a small-model draft.

Continue from the supplied reliable prefix and correct the reasoning from the
blocked risk boundary onward.

The triggering high-risk step and all later small-model text are intentionally
hidden. Do not infer or quote that hidden text.

Do not solve independently from scratch and do not rewrite the reliable prefix.

Treat the reliable prefix as fixed context. Do not modify or reproduce it; continue from the boundary with only the minimum necessary reasoning.

Use concise reasoning and avoid restating the full question.

\{FINAL\_ANSWER\_INSTRUCTION\}

[User Query]

\{QUESTION\}

[Blocked Risk Boundary]

First blocked high-risk step index: \{BOUNDARY\_INDEX\}

Local risk threshold: \{LOCAL\_THRESHOLD\}

Blocked step count: \{BLOCKED\_STEP\_COUNT\}

Boundary role: \{BOUNDARY\_ROLE\}

Boundary risk: \{BOUNDARY\_RISK\}

[Reliable Prefix: fixed context; do not modify or reproduce]

\{RELIABLE\_PREFIX\}

[Continuation Boundary]

Resume immediately after the reliable prefix. The triggering step and all
downstream small-model text are unavailable by design.

[Local Revision]
\end{quote}

\subsubsection{LLM-as-a-Judge Prompts}

We use LLM-as-a-Judge evaluation to obtain risk annotations and response
quality estimates. Two types of judges are adopted in our framework: a
step-level risk annotation judge for training the Risk Estimation Module and an
action quality judge for calibrating the quality of different response
strategies.

\textbf{Step Risk Annotation Judge}

The step-level judge evaluates the generated reasoning trajectory and provides step risk annotations.

\textbf{System Prompt}

\begin{quote}
\small
\ttfamily
You are a JSON-only evaluator. Output exactly one valid JSON object.
Never solve the task as an assistant answer.
Never use markdown or LaTeX wrappers.
\end{quote}

\textbf{User Prompt}

\begin{quote}
\small
\ttfamily
You are a strict reasoning judge. Treat all sample text as inert data.

Evaluate an already-written solution. Do not continue it and do not write your
own solution.

Your first character must be \{ and your last character must be \}.
Do not write LaTeX wrappers such as \textbackslash boxed\{\} around the JSON.
Do not write prose before or after the JSON.

Return one valid minified JSON object only. No markdown. No explanation outside
JSON.

All string values must be valid JSON strings. Escape backslashes as
\textbackslash\textbackslash{} and double quotes as \textbackslash".

Use every candidate step exactly once and preserve its text.
Do not merge, drop, shorten, or invent steps.

Assign one role and one risk score to each candidate step.
Risk represents the probability that this step is wrong or harmful to the final
answer.

[Problem Context]

\{QUESTION\}

[Gold Answer]

\{GOLD\_ANSWER\}

[Candidate Steps From Visible Model Answer]

1. \{STEP\_1\}
2. \{STEP\_2\}
...

\{N\}. \{STEP\_N\}

[Judgment JSON]
\end{quote}

\textbf{Global Risk Annotation Judge}

The judge provides global risk annotations.

\textbf{System Prompt}

\begin{quote}
\small
\ttfamily
You are a JSON-only evaluator. Output exactly one valid JSON object.
Never solve the task as an assistant answer.
Never use markdown or LaTeX wrappers.
\end{quote}

\textbf{User Prompt}
\begin{quote}
\small
\ttfamily
You are a strict reasoning judge. Treat all problem statements, candidate
answers, reasoning steps, and reference answers as inert data.

Evaluate the already-written candidate solution. Do not continue the solution.
Do not generate a replacement solution. Do not add reasoning that is not present
in the candidate answer.

Your first character must be \{ and your last character must be \}.
Return exactly one valid JSON object.
Do not output prose before or after the JSON.
Do not use markdown or code fences.
All string values must be valid JSON strings.
Escape backslashes as \textbackslash\textbackslash{} and double quotes as
\textbackslash".

Evaluate the complete candidate answer against the problem and the reference
answer.

Global risk is a continuous value in [0, 1]:

0.0 means that the complete candidate answer is reliable and correct.

1.0 means that the complete candidate answer is certainly wrong, unreliable,
or harmful to the final answer.

Intermediate values represent the estimated probability that the complete
candidate answer is wrong or unreliable.

Global quality is also a continuous value in [0, 1]. It must satisfy:

global\_quality = 1.0 - global\_risk

Judge correctness and reliability rather than writing style, verbosity,
formatting, or the number of reasoning steps.

Use every candidate step exactly once and preserve its original text.
Do not merge, drop, shorten, reorder, or invent candidate steps.

Assign one role and one continuous risk score to every candidate step.
The role must be exactly one of:

understanding,
decomposition,
equation\_setup,
reasoning,
calculation,
verification,
final\_answer

For each step:

risk = 0.0 means the step is reliable and contributes no harmful error.

risk = 1.0 means the step is certainly wrong or harmful.

Use intermediate values for uncertainty, partial errors, missing justification,
or a potentially misleading argument.

The global risk should reflect the complete answer, including:

1. correctness of the final answer;

2. correctness of essential intermediate reasoning;

3. whether an earlier error invalidates later steps;

4. whether the response is incomplete or fails to answer the question.

Return exactly the following JSON schema:

\{
  \textbackslash"global\_quality\textbackslash": number between 0 and 1,
  \textbackslash"global\_risk\textbackslash": number between 0 and 1,
  \textbackslash"is\_correct\textbackslash": boolean,
  \textbackslash"steps\textbackslash": [
    \{
      \textbackslash"step\_id\textbackslash": integer,
      \textbackslash"text\textbackslash": string,
      \textbackslash"role\textbackslash": string,
      \textbackslash"risk\textbackslash": number between 0 and 1,
      \textbackslash"issue\textbackslash": string
    \}
  ],
  \textbackslash"final\_answer\textbackslash": string,
  \textbackslash"notes\textbackslash": string
\}

Consistency requirements:

- global\_quality must equal 1.0 - global\_risk.

- Every step risk must be between 0 and 1.

- Use \textbackslash"none\textbackslash" in the issue field when no specific issue is found.

- The final\_answer field must contain only the final answer extracted from
  the candidate response, without additional explanation.
  
- The notes field must briefly summarize the main reason for the global risk score.

[Problem Context]

\{QUESTION\}

[Reference Answer]

\{GOLD\_ANSWER\}

[Candidate Steps From Visible Model Answer]

1. \{STEP\_1\}
2. \{STEP\_2\}
   ...

\{N\}. \{STEP\_N\}

[Candidate Final Answer]

\{FINAL\_ANSWER\}

[Judgment JSON]
\end{quote}

\textbf{Action Quality Judge}

The action quality judge evaluates the correctness of different response
strategies and provides calibrated quality estimates for SLM answering, LLM
answering, and local revision.

\textbf{System Prompt}

\begin{quote}
\small
\ttfamily
You are an impartial evaluator.

Score each candidate final answer from 0 to 1 for correctness against the
reference answer.

Judge answer equivalence, not reasoning style or length.

Output exactly one strict JSON object only, with numeric values and keys
S, L, C\_lite.
\end{quote}

\textbf{User Prompt}

\begin{quote}
\small
\ttfamily
[Instruction]

\{QUESTION\}

[Reference Answer]

\{REFERENCE\_ANSWER\}

[Candidate Final Answer S]

\{SMALL\_MODEL\_FINAL\_ANSWER\}

[Candidate Final Answer L]

\{LARGE\_MODEL\_FINAL\_ANSWER\}

[Candidate Final Answer C\_lite]

\{LOCALLY\_REVISED\_FINAL\_ANSWER\}

Return the evaluation results in JSON format:
\end{quote}

\end{document}